\documentclass[letterpaper, 10 pt, conference]{ieeeconf}  % Comment this line out if you need a4paper

\IEEEoverridecommandlockouts                              % This command is only needed if 
\usepackage{cite}
\usepackage{amsmath,amssymb,amsfonts}
\usepackage{graphicx}
\usepackage{textcomp}
\usepackage{xcolor}
\usepackage{multirow}
\usepackage{xspace}
\usepackage{algorithm}
\usepackage{algpseudocode}
\usepackage{colortbl}
\usepackage{fontawesome5}
\usepackage{threeparttable}
\usepackage{url}

\newcommand{\weh}{APXInf-RACE\xspace}
\newcommand{\we}{RACE\xspace}

\title{\bf
\weh: An Efficient Robot-Use Agent System via Cloud-Edge Collaboration from Routing Policy Search to Execution
}

\author{Jinhao Li$^{1,5,*}$, Xiaotian Qiu$^{2,5,*}$, Shan Huang$^{1,5}$, Jinchen Han$^{3}$, Chenxi He$^{3}$, Chao Yu$^{4}$, Shulin Zeng$^{3,4}$, \\Yu Wang$^{4}$ and Guohao Dai$^{1,3,5,}$\textsuperscript{\faEnvelope}% <-this % stops a space
\thanks{*Equal Contributions. $^{1}$Shanghai Jiao Tong University, $^{2}$Zhejiang University, $^{3}$Infinigence-AI, $^{4}$Tsinghua University, $^{5}$Shanghai Innovation Institute.}%
\thanks{\textsuperscript{\faEnvelope} Corresponding Author: daiguohao@sjtu.edu.cn.}
}

\begin{document}
\pagestyle{plain}

\maketitle
% \thispagestyle{empty}
% \pagestyle{empty}

%%%%%%%%%%%%%%%%%%%%%%%%%%%%%%%%%%%%%%%%%%%%%%%%%%%%%%%%%%%%%%%%%%%%%%%%%%%%%%%%
\begin{abstract}

Cloud-based foundation models have become a powerful reasoning backbone for robot-use agents (RUA), but repeated API calls incur substantial costs and latency. 
For example, a GPT-6-driven agent makes 18.4 API calls
per episode on Libero-Pro, with an average task completion
time of 225\,s and total API expenditure exceeding
\$1,700 across three evaluation seeds.
Model collaboration offers a promising alternative by delegating routine decisions to a smaller model while invoking cloud big models when needed.
Existing collaboration methods follow two main strategies. (1) Generate-then-verify methods use edge models to generate candidate responses for cloud verification, incurring additional computation from sampling multiple candidates. 
(2) Route-then-generate methods use a dedicated router to select between edge and cloud models before generation, adding latency to each decision. 
These overheads introduce additional computational and latency costs under the resource constraints of edge deployment for robot-use agents.
To address these issues, we present \we, a \underline{R}obot-use \underline{A}gent system via \underline{C}loud-\underline{E}dge collaborative with three contributions:
(1) Importance-Guided Routing Search. We organize planning, periodic invocation, and tool-error recovery into an importance-pruned configuration tree. Offline search requires an average of 1.50-3.18 episodes per task, while deployment uses rule lookup with near-zero routing overhead.
(2) Model-Sharing Concurrent Search System. Concurrent search workers share a resident VLA instance through a request queue, overlapping inference with API and tool waits. This design achieves a 3.3--5.2$\times$ search speedup.
(3) Runtime-Assisted Tool Interface Compaction. We remove redundant tool arguments and response fields through runtime binding and filtering, reducing output tokens by 27.1\% and input tokens by 10.8\%.
We evaluate \we on Libero-Pro, RoboCasa365, and RoboTwin.
Relative to cloud-only reasoning, it reduces GPT-6 Astra
calls per successful episode by 4.9$\times$, 9.7$\times$,
and 14.0$\times$, respectively, while reducing cloud API
cost per successful episode by 53.8\%,
62.5\%, and 89.3\%.
Compared with state-of-the-art collaboration methods,
\we advances the Pareto frontier between task success
and cloud API usage.
Real-world experiments on a Franka robot with Jetson Thor further demonstrate 18.3\% and 49.1\% lower end-to-end latency with 6$\times$ and 7$\times$ fewer cloud calls on two manipulation tasks.
The source codes are available at \url{https://github.com/RLinf/APXinf-robo}.

\end{abstract}

\section{INTRODUCTION}

\begin{figure}[t]
  \centering
  \includegraphics[width=\columnwidth]{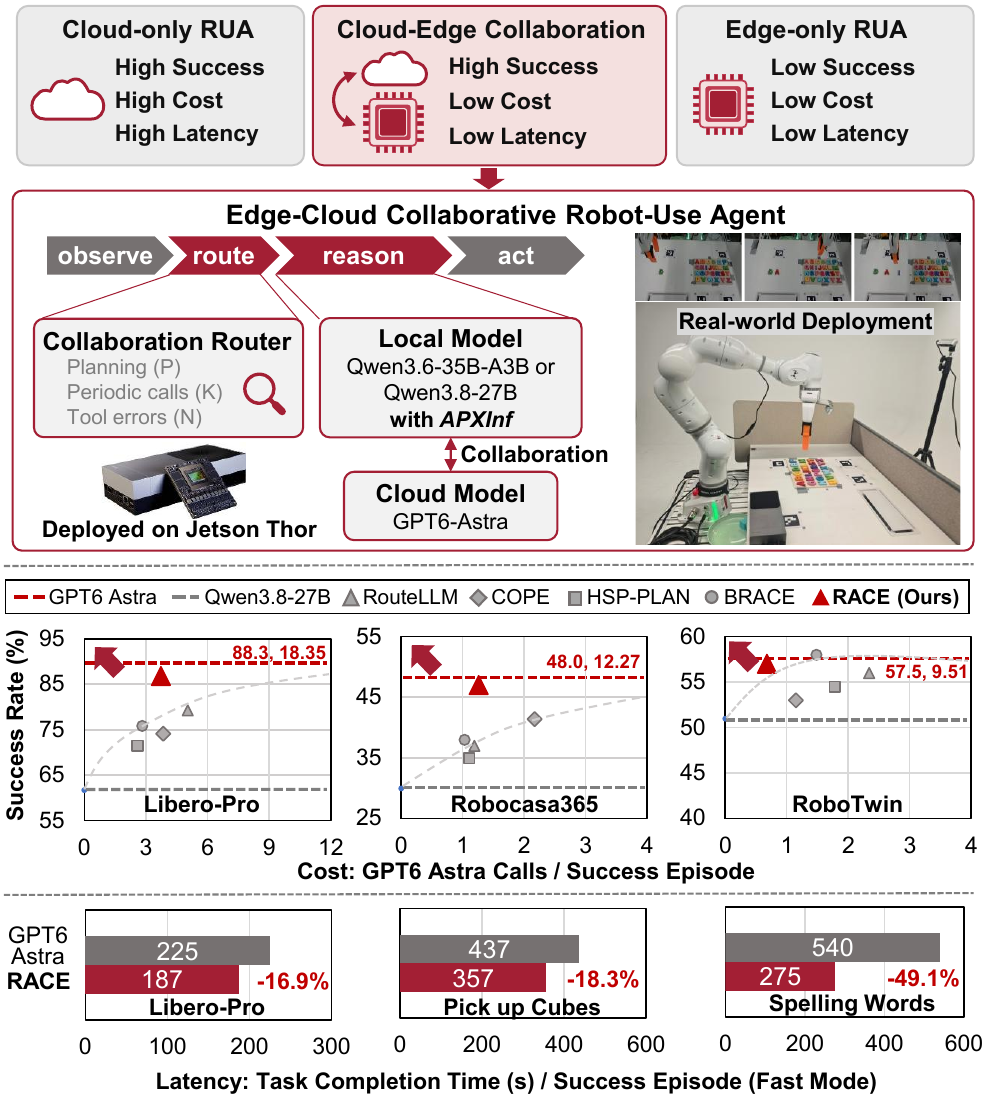}
  \vspace{-20pt}
  \caption{Overview of \weh, a robot-use agent
system deployed on Jetson Thor via cloud-edge collaboration. Bottom: task success rate versus GPT-6 Astra calls on three benchmarks (upper left is better) and task completion time on simulation and real-world tasks.}
  \vspace{-15pt}
  \label{fig:paleituo}
\end{figure}

\begin{figure*}[!t]
\centerline{\includegraphics[width=\linewidth]{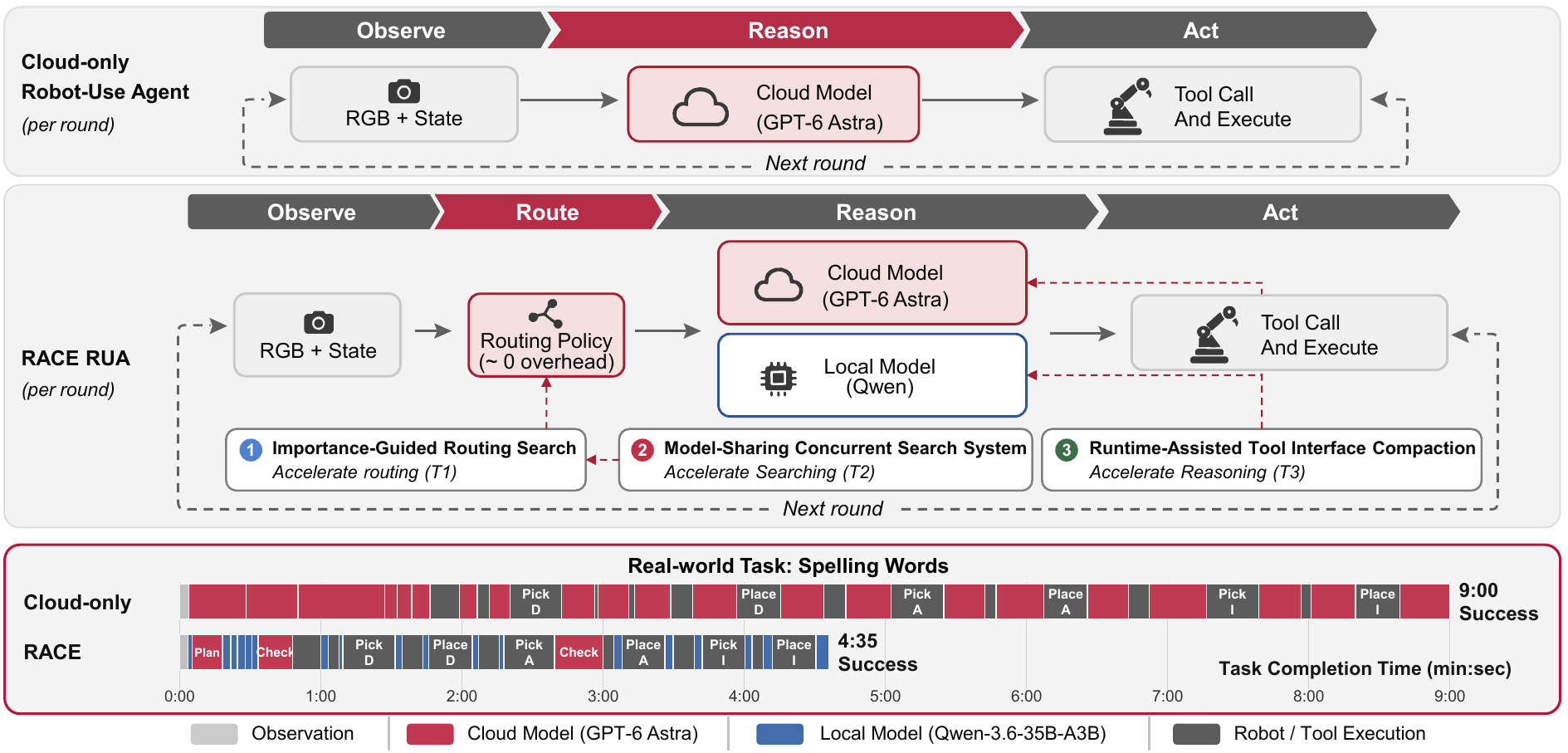}}
\vspace{-8pt}
\caption{Overview of \we and and its execution on a real-world word-spelling task. The cloud-only agent uses GPT-6 Astra for reasoning in every round (top). RACE selects either the local Qwen model or GPT-6 Astra in each round (middle). The execution traces (bottom) show that both agents completed the task successfully. In the runs shown, RACE took 4 min 35 s and the cloud-only agent took 9 min, a 46.3\% reduction in completion time.}
\vspace{-15pt}
\label{fig:overview}
\end{figure*}

Recent robot-use agent (RUA) systems empowered by powerful foundation models have demonstrated impressive capabilities for complex robotic manipulation, forming a closed perception‑action‑tool execution loop to handle diverse real‑world tasks~\cite{fu2026cap,zhang2026harness,chen2026show,ahn2022can,liang2023code}.
Nevertheless, real‑world robotic applications necessitate edge‑side deployment: robots must react promptly to dynamic environment changes.
Although offloading heavy reasoning to cloud‑hosted large models via API yields strong generalizability, deploying such cloud‑centric robot-use agents onto edge hardware introduces severe practical burdens. The closed‑loop nature of robot execution triggers frequent remote API invocations for high‑level planning, runtime monitoring, and failure recovery, leading to two dominant bottlenecks: substantial monetary costs and long end‑to‑end latency.
Empirical evaluations on Libero‑Pro~\cite{zhou2025libero} and RoboCasa365~\cite{nasiriany2026robocasa365} show that a GPT‑6‑driven embodied agent makes on average 18.4 and 12.3 cloud API calls per episode, accumulating total costs over \$1,700 and \$550 across three evaluation seeds, alongside wall‑clock latencies well above 200 seconds for a single manipulation episode~\cite{yang2026astranomy}.
For real‑robot robot-use agents running on edge platforms such as NVIDIA Jetson Thor under tight resource constraints, it remains a pressing practical challenge to reduce cloud reliance and shrink task completion time, while preserving high task success rates.
As illustrated in Fig.~\ref{fig:paleituo}, cloud-only agents achieve high task success, but repeated API calls drive up cost and prolong task execution.
Edge-only agents using small models can make individual decisions faster without incurring API charges, yet they complete fewer tasks successfully.

% \begin{figure*}[!t]
% \centerline{\includegraphics[width=\linewidth]{figures/overview.pdf}}
% \vspace{-10pt}
% \caption{Overview of \we.
% \textbf{Left:} Cloud-assisted embodied execution incurs substantial API costs and latency.
% \textbf{Middle:} Model collaboration introduces routing, policy construction, and local inference overhead.
% \textbf{Right:} \we addresses these overheads through Importance-Guided Routing Search for lightweight online routing, a Model-Sharing Concurrent Search System for efficient offline search, and Runtime-Assisted Tool Interface Compaction for reduced input and output tokens.}
% \vspace{-15pt}
% \label{fig:overview}
% \end{figure*}

To mitigate these bottlenecks for edge-deployed robot-use agents, local-cloud model collaboration offers a promising approach by assigning routine decisions to a smaller local model and invoking a cloud model selectively~\cite{leviathan2023fast,ye2026speculative,lee2026efficient,ong2025routellm,dao2026direct,alazraki2026sale}.
However, existing collaboration strategies are primarily optimized for reducing API cost, while largely overlooking the end-to-end latency constraints under closed-loop robotic interaction. 
A critical, often ignored truth is that local models on edge hardware can be slower than cloud calls: for instance, Qwen3.8-27B with BF16 may exceed 40\,s per decision on Jetson Thor, whereas a GPT-6 Astra API call only takes about 15\,s.
Two representative collaboration strategies are generate-then-verify and route-then-generate. 
Generate-then-verify methods first use a smaller model to produce candidate outputs, then assess whether to accept them through verification checks, invoking the larger model when needed~\cite{leviathan2023fast,ye2026speculative,lee2026efficient}. 
Route-then-generate methods instead select a model before producing an output. 
A router uses the query or execution context to choose models~\cite{ong2025routellm,dao2026direct,alazraki2026sale}. 
Although both strategies aim to reduce reliance on expensive models, their benefits depend on the cost of executing the collaboration mechanism and the cost of constructing the policy.

To jointly address the cost and latency burdens for edge-deployed robot-use agents, we identify three fundamental challenges that hinder effective deployment:
% This presents three challenges for efficient embodied agent deployment.
%
(1) First, collaboration introduces additional computation or latency during inference. Generate-then-verify methods perform candidate generation and acceptance checks before committing an output~\cite{leviathan2023fast,ye2026speculative,lee2026efficient}. COPE~\cite{lee2026efficient}, for example, samples eight candidates per decision, increasing the amount of local generation. Route-then-generate methods instead select a model before generation~\cite{ong2025routellm,dao2026direct,alazraki2026sale}, placing model selection on the execution path. 
% RouterArena reports a routing latency of 259 ms for the evaluated RouteLLM variant~\cite{lu2025routerarena}. 
For robot-use agents, these additional operations consume local resources and delay responses to environmental changes.
(2) Second, constructing a collaboration policy can require substantial data and computation before deployment. Learned routers rely on supervision about model performance, and neural routers additionally require parameter training. Even in the text-only setting, RouteLLM's causal-LLM router is trained by full-parameter fine-tuning of Llama3-8B on eight A100 80 GB GPUs for approximately 2,000 steps~\cite{ong2025routellm}. Adapting collaboration policies to embodied execution introduces a further practical cost: evaluating a policy requires interaction with the environment, including action execution, cloud calls, and tool operations. The cost of obtaining the policy must therefore be considered alongside its inference-time savings.
(3) Third, reducing cloud dependence requires the local model to handle more decisions on the edge, where the inference latency remains. Embodied inputs accumulate observations and interaction history, reaching 25K-125K tokens on typical benchmarks like Libero-Pro. Processing these inputs incurs substantial prefill latency, while generating 100-1,000 output tokens requires sequential autoregressive decoding. On Jetson Thor, Qwen3.8-27B deployed with TensorRT-Edge-LLM~\cite{nvidia_tensorrt_edge_llm} still takes over 15 seconds per decision. Reducing cloud calls alone is therefore insufficient to achieve low-latency embodied execution.

To address these issues, we present \we, a \underline{R}obot-use \underline{A}gent system via \underline{C}loud-\underline{E}dge collaborative with three key contributions:

% \begin{itemize}
    % \item 
    \textbf{(1) Importance-Guided Routing Search.}
    We construct a unified cloud-intervention space spanning planning, periodic invocation, and tool-error recovery, and apply importance-guided pruning to organize candidate configurations into a structured search path.
    By prioritizing planning and periodic invocation, offline search requires an average of 1.50-3.18 evaluation episodes per task and achieves near-zero inference-time routing overhead.
% Importance-guided pruning organizes the retained configurations into a tree-structured search path. For each task, offline search evaluates configurations sequentially through environment interaction and stops upon success. The selected configuration is stored for deployment, where routing requires only configuration lookup and rule checks. This design requires an average of 1.50-3.18 evaluation episodes per task and achieves near-zero inference-time routing overhead.

    % \item 
    \textbf{(2) Model-Sharing Concurrent Search System.}
    We observe that VLA models occupy substantial GPU memory, yet VLA inference accounts for only 4.2\% of episode execution time. Therefore, we enable concurrent search workers to share one resident VLA instance per GPU, overlapping inference with cloud API and environment waits. This design accelerates offline search by $3.3$--$5.2\times$.
% Multiple workers conduct independent task searches, while workers on the same GPU share a single resident VLA instance through a request queue. The queue serializes inference requests, allowing VLA inference to overlap with cloud API and tool waits across workers. By avoiding per-worker model replication, this architecture achieves a 2.9-3.8$\times$ search speedup compared with a separate-model-per-worker baseline.

    % \item 
    \textbf{(3) Runtime-Assisted Tool Interface Compaction.}
    We introduce a compact model-tool interface that replaces verbose memory paths with short references, binds runtime-known action arguments automatically, and filters redundant tool-response fields. By separating model decisions from information already available at runtime, this design reduces both generation and context overhead. On paired successful RoboTwin episodes, it reduces output and input tokens by 27.1\% and 10.8\%, respectively.

% \end{itemize}

We evaluate \we on Libero-Pro, RoboCasa365, and RoboTwin.
Relative to cloud-only reasoning, it reduces GPT-6 Astra
calls per successful episode by 4.9$\times$, 9.7$\times$,
and 14.0$\times$, respectively, while reducing cloud API
cost per successful episode by 53.8\%,
62.5\%, and 89.3\%.
Compared with state-of-the-art collaboration methods,
\we advances the Pareto frontier between task success
and cloud API usage.
Real-world experiments on a Franka robot with Jetson Thor with APXInf~\cite{apxinf} engine further demonstrate 18.3\% and 49.1\% lower end-to-end latency with 6$\times$ and 7$\times$ fewer cloud calls on two manipulation tasks.
\section{BACKGROUND AND RELATED WORK}

\begin{figure}[t]
  \centering
  \includegraphics[width=\columnwidth]{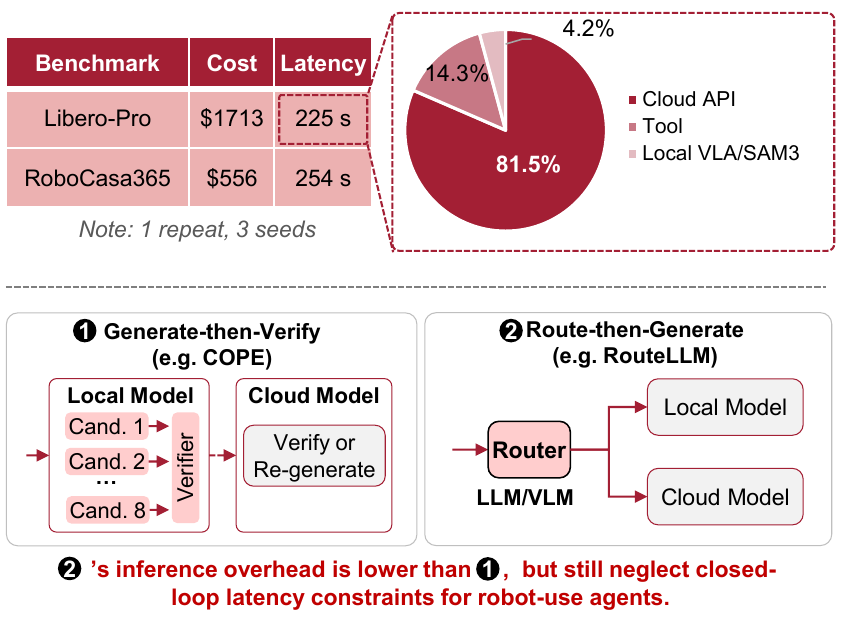}
  \vspace{-20pt}
  \caption{Time breakdown of robot-use agents and realted works on model collaboration bwtween large and small models.}
  \vspace{-15pt}
  \label{fig:background}
\end{figure}

\subsection{Embodied Agent Execution Flow}

An embodied agent uses a reasoning model to coordinate perception and action through tool calls~\cite{zhang2026harness,fu2026cap,chen2026show}. 
At each step, the model takes the task instruction, current observation, and interaction history as input and selects a tool with the required arguments. 
Tools include perception modules, analytic motion primitives, and vision-language-action (VLA) policies. 
Execution returns updated observations and feedback for subsequent decisions, forming a closed loop until the agent terminates or exhausts its execution budget.
%
% An embodied agent places a general-purpose reasoning model in a closed loop with the physical world~\cite{zhang2026harness,fu2026cap,chen2026show}.
% Given a task instruction, the agent repeatedly observes the environment, selects a tool, and uses the execution feedback to determine its next step. At each decision step, the reasoning model receives the instruction, the latest observation, and the interaction history, and produces a tool call specifying the operation and its arguments.
% The tool library connects high-level reasoning to environment interaction. Perception tools provide information such as object masks, spatial locations, and depth-based coordinates. 
% Action tools include analytic motion primitives and vision-language-action (VLA) policies that translate observations and instructions into robot actions. 
% After a tool call is executed, the environment returns updated observations and execution feedback, including any tool errors. The agent incorporates this information into its history and continues the loop, allowing it to revise its decisions or recover from failures. 
% An episode ends when the agent terminates or the execution budget is exhausted.
Recent embodied agent frameworks~\cite{zhang2026harness,fu2026cap,chen2026show} access powerful reasoning models through cloud APIs (e.g., GPT-6 Astra), introducing latency and monetary costs with each call. 
As shown in Fig.~\ref{fig:background}, cloud API calls account for 81.5\% of episode wall-clock time, compared with 14.3\% for tool execution and 4.2\% for local model inference. API expenditure exceeds \$1,700 across three seeds, highlighting the need to reduce cloud dependence.

\begin{figure}[t]
  \centering
  \includegraphics[width=\columnwidth]{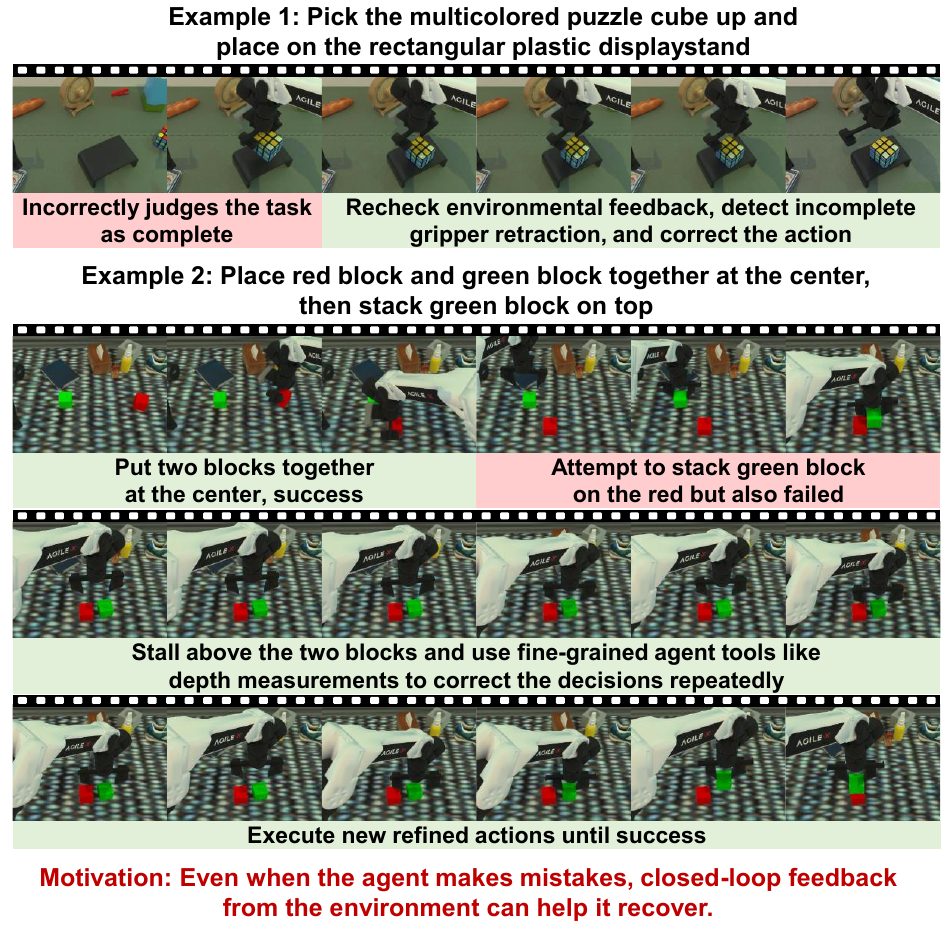}
  \vspace{-20pt}
  \caption{Closed-loop feedback enables error detection and
  recovery. The agent revisits a premature completion judgment
  in cube placement (top) and refines actions after a failed
  stacking attempt (bottom).}
  \vspace{-15pt}
  \label{fig:motivation}
\end{figure}

\subsection{Collaboration Between Large and Small Models}

\subsubsection{Generate-then-Verify}
In generate-then-verify methods, a small model proposes and a verifier decides whether to accept.
Speculative decoding~\cite{leviathan2023fast} drafts tokens with a small model and verifies them with the large model in a single parallel pass.
Speculative Actions~\cite{ye2026speculative} carries the idea to agents, predicting the next actions with a faster model and committing them only when the prediction matches.
COPE~\cite{lee2026efficient} samples multiple candidate outputs with the small model and escalates to the large model when they fail to reach consensus.
Every decision thus pays for extra small-model samples or an additional verification pass.

\subsubsection{Route-then-Generate}
In route-then-generate methods, a router selects the model before generation.
RouteLLM~\cite{ong2025routellm} trains routers on preference data to choose between a strong and a weak model for each query.
DIRECT~\cite{dao2026direct} trains a router that assigns each subtask of an embodied planner to a model configuration from scene context, and SALE~\cite{alazraki2026sale} routes tasks through plan bids scored with a shared auction memory.
Others escalate step by step, triggered by the agent's self-evaluation~\cite{gao2026agentcollab} or by action ambiguity~\cite{park2026sag}.
robot-use agents also invoke strong models at fixed points of execution, such as global planning or replanning after failures~\cite{you2026verifiable,liu2026replanning}.
Every query or step thus incurs a routing decision, and learned routers additionally require routing data collected over the whole model pool.

\subsection{Motivation}

% Comparing query-level LLM routing with the execution
% characteristics of robot-use agents motivates our key observation: 
% \textbf{Execution feedback provides routing signals.}
% Query-level routers typically select a model by predicting
% its suitability from the current input.
% Embodied execution offers an additional source of information:
% each tool invocation returns observations and execution feedback
% that inform subsequent decisions.
% The agent also maintains structured execution state, including
% the planning phase, the number of steps since the last cloud
% invocation, and consecutive tool errors.
% Therefore, these signals allow us to reformulate model selection
% as lightweight rule-based checks on execution state,
% avoiding an additional model inference pass over
% the full context.
%

\textbf{Execution feedback relaxes the requirement for precise routing.}
Query-level routers typically predict model suitability solely from the static input context before execution, where misrouting leads to irreversible failure.
Embodied execution, however, continuously streams observations and tool feedback that expose the real consequences of model decisions.
As shown in Fig.~\ref{fig:motivation}, subsequent environmental feedback can reveal an incorrect completion judgment or a failed action, allowing the agent to revisit and revise its model-selection decisions.
Model selection can therefore draw on runtime execution progress and failure signals as corrective supervision, rather than relying solely on brittle, context-only predictions of model capability.
This distinguishes our design from prior route-then-generate methods, which demand an accurate router upfront to avoid costly rollout failures.
\section{IMPORTANCE-GUIDED ROUTING SEARCH}
\label{sec:routing_search}

\subsection{Challenge and Insight}

Mainstream routing methods such as RouteLLM~\cite{ong2025routellm} adds model inference to every
decision~\cite{ong2025routellm}.
As observations and interaction history accumulate,
routing inputs reach 25K-125K tokens on Libero-Pro,
taking over 15 seconds per decision with Qwen3.8-27B
on Jetson Thor.
Even a smaller router requires additional context processing,
undermining the latency benefits of model collaboration.
%
% We instead investigate whether cloud intervention can be determined through explicit execution rules, avoiding model-based routing altogether.
% Existing embodied collaboration methods provide useful starting points.
% HSP-Plan~\cite{you2026verifiable} and BRACE~\cite{liu2026replanning} employ strong models for global planning or assistance when local execution fails.
% Table~\ref{tab:importance} evaluates each intervention independently against the small-model-only (Qwen3.8-27B) baseline on Libero-Pro, RoboCasa365 and RoboTwin Benchmarks. 
% Planning improves success rates by 3.0-9.8\% across the three benchmarks, while periodic invocation yields gains of 4.0-12.1\%. 
% Tool-error recovery provides smaller gains of 0.7-3.7\%. These consistent trends motivate prioritizing planning and periodic invocation in the search, and refining the recovery threshold only when the initial configurations fail.
% Although each intervention improves task success, none individually closes the gap to the GPT-6 Astra-only baseline.
% These results suggest that assistance restricted to planning and explicit failures is insufficient.
% Execution errors can accumulate before a tool reports failure, motivating periodic cloud intervention to reassess progress and adjust subsequent decisions~\cite{zhao2023learning,belkhale2023hydra,fan2025diffusion}.
% These observations suggest that cloud intervention can be governed by configurable execution rules that provide both proactive assistance and reactive recovery, avoiding context-dependent model inference at each routing decision.
%
We instead explore cloud intervention through explicit
execution rules.
HSP-Plan~\cite{you2026verifiable} and
BRACE~\cite{liu2026replanning} provide starting points
through cloud-assisted planning and failure recovery.
However, errors may accumulate before tools report failure,
motivating periodic intervention to reassess progress.
Table~\ref{tab:importance_eval} shows that planning and periodic
invocation improve success by 8.6 and 10.5 percentage points
on average, compared with 4.9 for tool-error recovery.
Although each intervention improves task success, none individually closes the gap to the GPT-6 Astra-only baseline.
These results suggest that assistance restricted to planning and explicit failures is insufficient.
Execution errors can accumulate before a tool reports failure, motivating periodic cloud intervention to reassess progress and adjust subsequent decisions~\cite{zhao2023learning,belkhale2023hydra,fan2025diffusion}.
These observations suggest that cloud intervention can be governed by configurable execution rules that provide both proactive assistance and reactive recovery, avoiding context-dependent model inference at each routing decision.

\subsection{Method}

\subsubsection{Configurable intervention rules}
We represent a collaboration policy using three configurable intervention rules:
\begin{equation}
    \theta=(P,K,N),
\end{equation}
where $P\in\{0,1\}$ indicates whether cloud-assisted planning is enabled, $K$ specifies the periodic cloud invocation interval, and $N$ specifies the number of consecutive tool errors that triggers cloud-assisted recovery.
These rules define a configuration space
\begin{equation}
    \Theta=\mathcal{P}\times\mathcal{K}\times\mathcal{N}.
\end{equation}
Enabling planning or decreasing $K$ or $N$ increases the configured level of cloud assistance.

\subsubsection{Task-specific configuration search}
For each task $\tau$, we begin with the configuration that provides the least cloud assistance:
\begin{equation}
    \theta_{\mathrm{init}}
    =(0,K_{\max},N_{\max}),
\end{equation}
where $K_{\max}=\max\mathcal{K}$ and $N_{\max}=\max\mathcal{N}$.
This configuration disables cloud-assisted planning and uses the longest candidate invocation interval and the highest candidate error threshold.

We choose $K_{\max}$ below the average number of cloud calls in successful episodes of the GPT-6 Astra-only baseline:
\begin{equation}
    K_{\max}<\bar{C}_{\mathrm{GPT}},
    \qquad
    \bar{C}_{\mathrm{GPT}}
    =\frac{1}{|\mathcal{E}_{\mathrm{succ}}|}
      \sum_{e\in\mathcal{E}_{\mathrm{succ}}}C_e,
\end{equation}
where $C_e$ denotes the number of cloud calls in episode $e$.
We set $K_{\max}$ to 6, 12, and 8 for Libero-Pro, RoboCasa365, and RoboTwin, respectively, and set $N_{\max}=4$.

Each trial executes one episode under the current configuration and obtains a binary task-success signal from the environment.
Search terminates as soon as a configuration succeeds.
Otherwise, it proceeds to the next configuration along a prescribed search path.
The selected configuration is stored in a task-to-configuration lookup table for deployment.

\begin{figure}[t]
  \centering
  \includegraphics[width=\columnwidth]{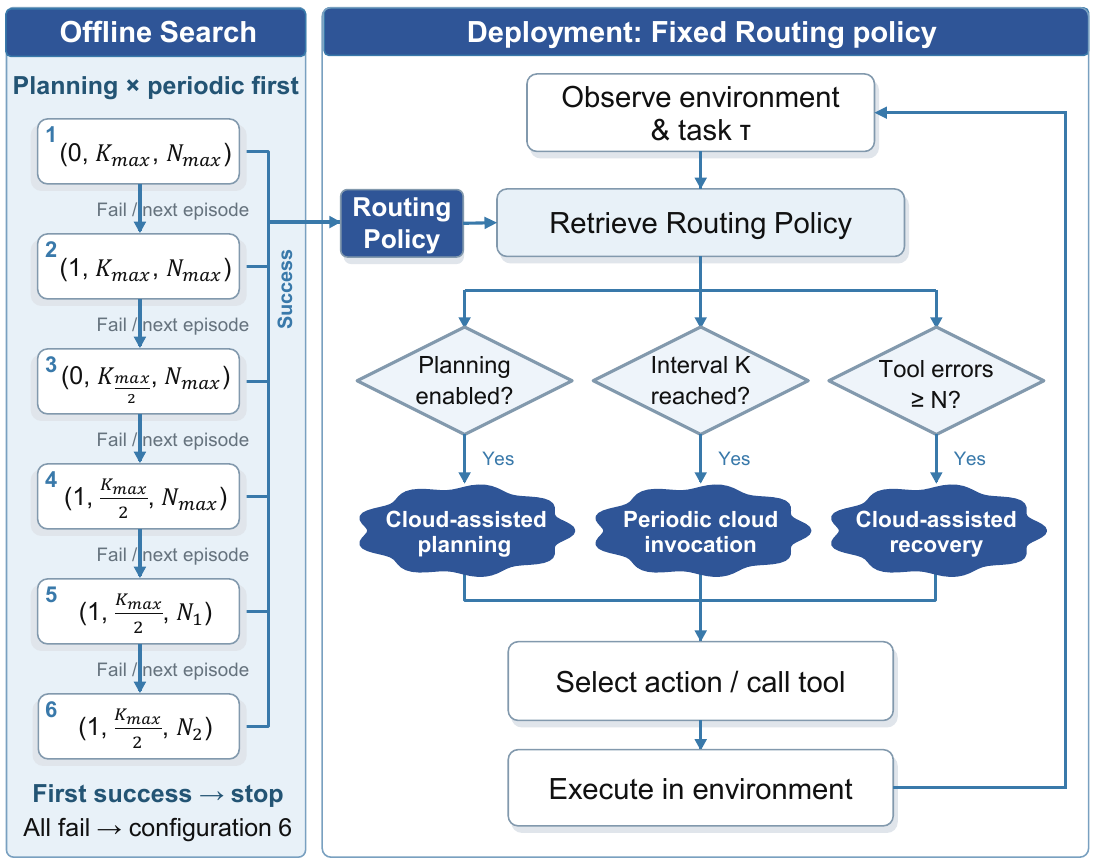}
  \vspace{-20pt}
  \caption{Offline search prioritizes planning and periodic invocation before refining tool-error recovery, stopping at the first successful configuration and falling back to configuration 6 if all trials fail.}
  \vspace{-15pt}
  \label{fig:m1}
\end{figure}

\subsubsection{Importance-guided search-path construction}

Starting with minimal cloud assistance leaves a key question: which intervention rule should be adjusted after a failed trial?
Enabling planning, shortening the invocation interval, and lowering the error threshold provide different forms of assistance and need not contribute equally to task success.
Exploring all possible combinations would require costly environment evaluations.

Our single-dimension evaluations show that planning and periodic invocation contribute more to task success than tool-error recovery.
We therefore first explore their cross-product while fixing the recovery threshold at $N_{\max}$.
The configurations are evaluated in the following order:
\begin{equation}
\begin{aligned}
    &(0,K_{\mathrm{max}},N_{\max}),\quad
      (1,K_{\mathrm{max}},N_{\max}),\\
    &(0,K_{\mathrm{max}}/2,N_{\max}),\quad
      (1,K_{\mathrm{max}}/2,N_{\max}).
\end{aligned}
\end{equation}
Search terminates upon the first successful episode.
Only if all four configurations fail do we lower the recovery threshold, keeping planning enabled and the shorter invocation interval:
\begin{equation}
    (1,K_{\mathrm{max}}/2,N_1),\quad
    (1,K_{\mathrm{max}}/2,N_2),
    \quad N_2<N_1<N_{\max}.
\end{equation}

This importance-guided pruning produces a tree-structured space of six configurations, prioritizing planning and periodic invocation while refining error recovery only when needed.
During configuration search, we follow the seed-separation protocol used in Harness-VLA~\cite{zhang2026harness}, using seeds distinct from those reserved for final evaluation.

\subsubsection{Inference-time routing}
During deployment, the agent retrieves the configuration associated with its task from $\mathcal{T}$. It then checks whether cloud-assisted planning is enabled, whether the periodic invocation interval has been reached, and whether the consecutive tool-error count has reached the recovery threshold. These checks use execution state already maintained by the agent and require neither candidate generation nor a separate router inference pass.
The configuration remains fixed during task execution, while cloud intervention depends on the evolving execution state. By moving configuration selection offline and retaining only configuration lookup and rule checks online, our method achieves near-zero routing overhead during collaborative inference.

% \subsection{Analysis}
% During configuration search, we follow the seed-separation protocol used in Harness-VLA and CAP-X~\cite{zhang2026harness,fu2026cap}, using seeds distinct from those reserved for final evaluation. 
% Although each task requires a separate routing configuration, importance-guided pruning limits the search to six candidates. 
% On RoboTwin, early termination reduces the average to 2.36 configuration evaluations per task, each requiring one episode.
% Unlike learned routers that require parameter optimization, our method constructs routing policies directly through environment interaction. For example, RouteLLM's router requires full-parameter fine-tuning of LLM models~\cite{ong2025routellm}.
% Our method avoids this training stage and deploys the selected configurations through lightweight rule checks.
\section{MODEL-SHARING CONCURRENT SEARCH SYSTEM}
\label{sec:concurrent_search}

\subsection{Challenge and Insight}

Routing search avoids router training, but every configuration evaluation is a complete embodied episode, so search cost grows with the number of tasks and the configurations evaluated per task.
On RoboCasa365, an episode takes 12 to 47 minutes depending on the task category, and our two configuration searches comprise 165 and 220 episodes, corresponding to 104 and 122 hours of sequential execution.
% Source: RoboCasa365 Stage-2 searches s2_full and s2k63_full (sys_meas/reports/seq_search_time_20261106.out).
Parallel execution is limited by GPU memory rather than computation.
Each episode keeps its VLA policy, and perception models where used, resident on the GPU throughout execution.
For example, one RLDX~\cite{kim2026rldx} VLA instance occupies 16.7\,GB, so a 48\,GB budget admits only two replicas and therefore two concurrent episodes.
% GB = GiB throughout this section: RLDX server 17,118 MiB (E5 M1); budget 49,152 MiB; three replicas (51,354 MiB) exceed it.
%
We instead investigate whether concurrent search episodes can share resident models rather than replicate them.
% Existing systems provide useful starting points.
% RLinf schedules heterogeneous reinforcement-learning components by combining collocated and pipelined execution~\cite{yu2025rlinf}, and multi-model serving systems multiplex several models over the same accelerators~\cite{li2023alpaserve,duan2024muxserve}.
An embodied agent episode, however, rarely occupies the GPU: it alternates among model API calls, CPU-based simulation and rendering, and short VLA forward passes.
In our RoboCasa365 measurements, a single search worker keeps the GPU busy for only 3.5\% of its execution time, and on Libero-Pro local model inference accounts for 4.2\% of execution time (Fig.~\ref{fig:overview}).
% Source: E5 pilot, one worker: 756 forward passes per hour x 0.165 s median compute = 3.5%.
These observations suggest that one resident model instance can serve many concurrent search workers, whose inference requests fill each other's idle gaps.

\begin{figure}[t]
  \centering
  \includegraphics[width=\columnwidth]{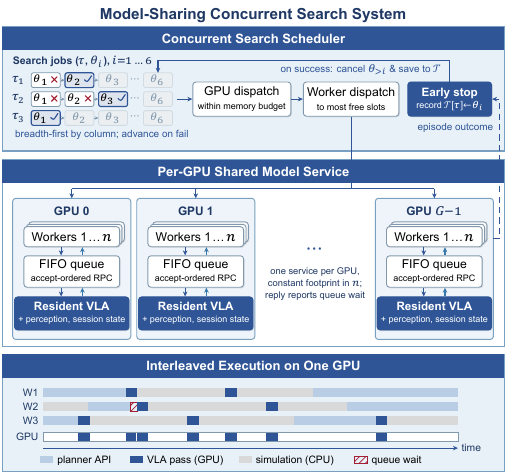}
  \vspace{-20pt}
  \caption{Concurrent search dispatches one job per task and configuration, advances a task only after a failed configuration, and cancels its remaining configurations at the first success while recording the selected policy in $\mathcal{T}$. Workers on each GPU share one resident VLA instance with per-session state through a FIFO request queue.}
  \vspace{-15pt}
  \label{fig:m2}
\end{figure}

\subsection{Method}

\subsubsection{Concurrent search scheduling}
We decompose routing search into jobs, each evaluating one configuration $\theta_i$ on one task $\tau$.
The jobs of a task form a chain: $(\tau,\theta_{i+1})$ becomes ready only after $(\tau,\theta_i)$ fails, whereas different tasks run concurrently.
The scheduler dispatches ready jobs in breadth-first order, so that every task's $i$-th configuration is evaluated before any $(i+1)$-th configuration.
When a configuration succeeds, the scheduler cancels the task's remaining configurations and records the result in the lookup table $\mathcal{T}$.
GPU dispatch places model services and workers on GPUs within the memory budget, and worker dispatch assigns each ready job to the service with the most free worker slots.

\subsubsection{Per-GPU shared model service}
Each GPU hosts one resident model service, and search workers attach to it as clients instead of loading their own copies.
The service extends the session-aware RPC server of the underlying harness~\cite{zhang2026harness}, which keeps each worker's episode state, such as action history, under its own session.
Inference requests from all sessions enter a first-in-first-out queue, which orders each request when its connection is accepted, and are served one forward pass at a time.
Because the simulators render on the CPU and the policy state does not grow with the number of sessions, the service footprint stays constant as workers are added.
Each response also reports the request's queueing time, which the worker excludes from its execution-time budget, as the harness already does for its shared perception service.

\section{RUNTIME-ASSISTED TOOL INTERFACE COMPACTION}
\label{sec:tool_compaction}

\subsection{Challenge and Insight}
Previous two techniques can reduce policy construction
and online routing overhead, but the local reasoning
model remains a major source of latency.
On Jetson Thor, Qwen3.8-27B-NVFP4 deployed with
TensorRT-Edge-LLM~\cite{nvidia_tensorrt_edge_llm}
still takes over 15 seconds per decision, comparable
to the GPT-6 Astra API.
% Efficient routing alone therefore does not ensure
% low-latency edge execution.
%
%
Our insight is that part of this computation serves interface requirements rather than decision-making.
The model generates verbose tool arguments that are already available at runtime, while redundant tool-response fields accumulate in subsequent inputs.
Delegating known arguments to the runtime and filtering redundant responses reduces both decoding and prefill workloads without changing the underlying tool execution.

\subsection{Method}

\begin{figure}[t]
  \centering
  \includegraphics[width=\columnwidth]{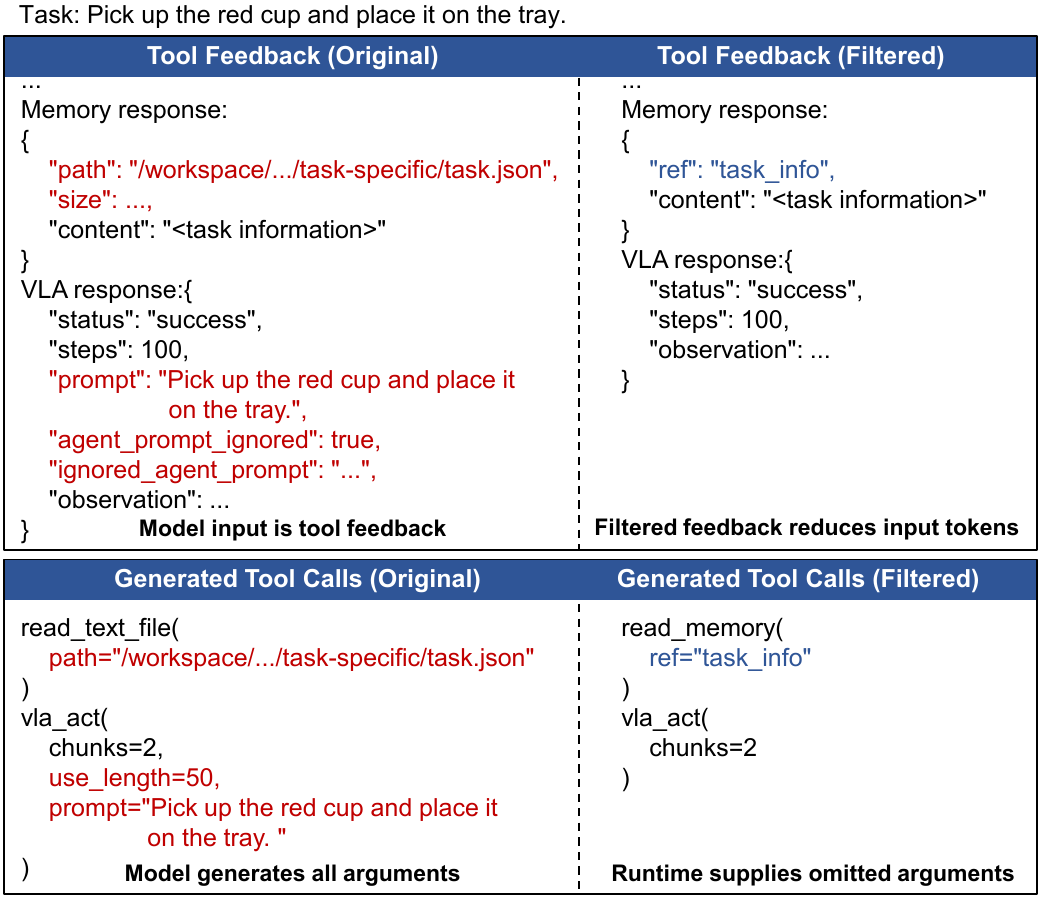}
  \vspace{-20pt}
  \caption{Runtime-assisted tool interface compaction. Red highlights indicate removed or replaced fields, while the blue indicate compact references.}
  \vspace{-15pt}
  \label{fig:m3}
\end{figure}

As illustrated in Fig.~\ref{fig:m3}, we place a compact interface between the reasoning model and the tools to reduce redundant model inputs and outputs. The model generates decision-dependent arguments, while the runtime supplies information already available to the system.
For memory access, we replace absolute file paths with short references exposed in the tool schema. The runtime resolves each reference through a lookup table and returns the document content without file paths, sizes, or other filesystem metadata. For VLA invocation, the model specifies only the chunk count. The runtime supplies the default execution length and obtains the task instruction from the environment, avoiding repeated generation of fixed arguments and task text.
After tool execution, the interface removes repeated instructions and prompt-handling metadata from responses before appending them to the interaction history. Document content, execution status, step counts, and observations are retained, subject to the existing memory-read limit. We update the tool schemas and prompt instructions accordingly, while preserving the underlying VLA policy and tool execution.

% Our approach is orthogonal to prompt compression and plan caching: LLMLingua compresses prompts before inference~\cite{jiang2023llmlingua}, whereas plan caching reuses existing plans to avoid repeated planning~\cite{zhang2025apc,kim2026agenticcache}. Other tool-interface optimizations adapt schemas to small-model naming conventions~\cite{lee2026patool} or compose robot primitives into code cells with selective observation returns~\cite{si2026pyrua}.

% \subsection{Analysis}

% We evaluate interface compaction with Qwen3.8-27B on RoboTwin. It reduces average output tokens per episode from 1,337.5 to 974.7 (27.1\%) and average input tokens from 132,920.5 to 118,575.9 (10.8\%), lowering decoding and prefill workloads by removing interface redundancy while preserving task-relevant information.
% %
% Our approach is orthogonal to prompt compression and plan caching: LLMLingua compresses prompts before inference~\cite{jiang2023llmlingua}, whereas plan caching reuses existing plans to avoid repeated planning~\cite{zhang2025apc,kim2026agenticcache}. Other tool-interface optimizations adapt schemas to small-model naming conventions~\cite{lee2026patool} or compose robot primitives into code cells with selective observation returns~\cite{si2026pyrua}.

\section{EVALUATION}
\label{sec:evaluation}

\subsection{Setup}
\label{sec:eval_setup}

\textbf{Benchmarks and models.}
We evaluate \we on Libero-Pro~\cite{zhou2025libero},
RoboCasa365~\cite{nasiriany2026robocasa365}, and
RoboTwin~\cite{mu2024robotwin}.
We use Qwen3.8-27B as the local small model and
GPT-6 Astra as the cloud large model.
The underlying VLA policies remain frozen throughout
policy search and evaluation.
Table~\ref{tab:eval_setup} summarizes the benchmark
configurations.

\textbf{Hardware and implementation.}
Offline policy search for Libero-Pro, RoboCasa365,
and RoboTwin runs on Jetson Thor, H100, and RTX 4090
platforms, respectively.
To reduce search wall-clock time, we execute multiple
search workers concurrently.
Qwen3.8-27B uses a pre-quantized NVFP4 checkpoint
throughout our experiments.
For RoboTwin, whose backend does not support ARM architecture,
we serve the model on local RTX Pro 6000 GPUs
using vLLM~\cite{kwon2023vllm}.
For all other experiments, we deploy it on Jetson Thor
using TensorRT-Edge-LLM~\cite{nvidia_tensorrt_edge_llm}.
Both search and evaluation workers access this
service, independently of the platform running the
environment and tools.

\textbf{Baselines.}
We compare \we with six baselines:
small-model-only and cloud-model-only agents,
COPE~\cite{lee2026efficient},
RouteLLM~\cite{ong2025routellm},
HSP-Plan~\cite{you2026verifiable}, and
BRACE~\cite{liu2026replanning}.
The single-model baselines use Qwen3.8-27B or
GPT-6 Astra for every decision.
Our COPE implementation generates four local candidates
and performs a local selection pass per decision.
The RouteLLM-based baseline uses Qwen3.8-27B as
the router.
All methods use the same benchmark-specific harness,
tool implementations, and execution budgets.

\textbf{Search and evaluation protocol.}
Search seeds are disjoint from evaluation seeds.
For each task, \we evaluates at most six configurations
and stops at the first successful episode.
The selected task-specific configuration remains fixed
during evaluation.
We set $N_{\max}$=4, $N_1$=3, and $N_2$=2.
Invocation intervals, evaluation
seeds, and repetitions are listed in
Table~\ref{tab:eval_setup}.
We evaluate each method over 240, 200 and 200 episodes on Libero-Pro, RoboCasa365 and RoboTwin, respectively.
% (80 tasks $\times$ 1 seed $\times$ 3 repeats),
% 200 episodes on RoboCasa365,
% (50 tasks $\times$ 2 seeds $\times$ 2 repeat),
% and 200 episodes on RoboTwin.
% (50 tasks $\times$ 2 seeds $\times$ 2 repeats).
%
% \textbf{Fast-mode configurations.}
\we with fast mode uses Qwen3.6-35B-A3B-NVFP4 as the local
planner, together with benchmark-specific intervention
settings.
On Libero-Pro, we set $K=1$ for the \texttt{long},
\texttt{long\_swap}, \texttt{goal}, and
\texttt{goal\_swap} suites.
On RoboCasa365, the tasks for which offline search
finds no successful configuration use cloud-only reasoning.
For real-world experiments, we separately use the A3B
planner with a fixed configuration $P=1$, $K=6$, and $N=3$.

\begin{table}[t]
\centering
\caption{Experimental configurations.
Search seeds are disjoint from final evaluation seeds.}
\vspace{-8pt}
\label{tab:eval_setup}
\scriptsize
\setlength{\tabcolsep}{3pt}
\begin{tabular}{|l|c|c|c|}
\hline
 & Libero-Pro~\cite{zhou2025libero} & RoboCasa365~\cite{nasiriany2026robocasa365} & RoboTwin~\cite{mu2024robotwin} \\
\hline
Number of Tasks & 80 & 50 & 50 \\
\hline
Search seed & 0 & 11 & the 1st Seed  \\
\hline
Evaluation seeds & 1 & 1, 2 & the 2nd and 3rd Seed \\
\hline
Repeats per seed & 3 & 2 & 2 \\
\hline
Evaluation tasks & 240 & 200 & 200 \\
\hline
VLA policy & $\pi_{0.5}$~\cite{intelligence2025pi} & RLDX-1~\cite{kim2026rldx} & LingBot-VLA~\cite{wu2026pragmatic} \\
\hline
$K_{\max}$ & 6 & 12 & 8 \\
\hline
GPT-6 Astra Effort & Low & High & High \\
\hline
\end{tabular}
\vspace{-15pt}
\end{table}

\textbf{Metrics.}
We report task success rate (SR) over all evaluation
episodes.
Cloud calls (Calls), cloud API cost (Cost), and task completion time (end-to-end latency, Time) are averaged over successful episodes.
Cost includes only GPT-6 Astra API expenditure,
with cached input tokens priced separately.
Time measures end-to-end episode wall-clock time,
including local and cloud reasoning, routing or
verification, tool execution, and environment interaction.
For Table~\ref{tab:overall}, time is averaged over
successful episodes; Table~\ref{tab:all_cost}
additionally includes failed episodes, measured until
termination or budget exhaustion.
For offline search, we report evaluated episodes,
cloud calls, API expenditure, and elapsed time across
all search trials, including failures.
Elapsed search time includes model initialization.
For interface compaction, input and output tokens
are accumulated per episode and averaged over paired
successful episodes.

\begin{table*}[t]
\centering
\caption{Overall performance on three benchmarks.
Time denotes end-to-end task completion time.
Calls, cost, and time are averaged over successful episodes.}
\vspace{-8pt}
\label{tab:overall}
\scriptsize
\setlength{\tabcolsep}{5pt}
\renewcommand{\arraystretch}{1}
\begin{threeparttable}
\begin{tabular}{|l|c|c|c|c|c|c|c|c|c|c|c|c|}
\hline
& \multicolumn{4}{c|}{Libero-Pro}
& \multicolumn{4}{c|}{RoboCasa365}
& \multicolumn{4}{c|}{RoboTwin} \\
\cline{2-13}
Method
& SR(\%) $\uparrow$ & Calls $\downarrow$ & Cost(\$) $\downarrow$ & Time(s) $\downarrow$
& SR(\%) $\uparrow$ & Calls $\downarrow$ & Cost(\$) $\downarrow$ & Time(s) $\downarrow$
& SR(\%) $\uparrow$ & Calls $\downarrow$ & Cost(\$) $\downarrow$ & Time(s) $\downarrow$ \\
\hline
Small-only{\tiny(Qwen3.8-27B)}
& 61.7 & -- & -- & 362
& 30.0 & -- & -- & 124
& 51.0 & -- & -- & 360 \\
Cloud-only{\tiny(GPT6 Astra)}
& 88.3 & 18.35 & 3.81 & 225
% & 78.3 & 18.35 & 7.14 & 395.8
& 48.0 & 12.27 & 0.72 & 254
& 57.5 & 9.51 & 2.33 & 408 \\
% \hline
% PEAR~\cite{tang2026training} 
% & 45.5 & -- & -- & 667.9
% & -- & -- & -- & --
% & -- & -- & -- & -- \\
% SenseNova~\cite{cai2026has} 
% & 74.0 & -- & -- & 542.9
% & -- & -- & -- & --
% & -- & -- & -- & -- \\
\hline
COPE~\cite{lee2026efficient}
& 74.1 & 3.84 & 1.39 & 692
& 41.5 & 2.17 & 0.22 & 384
& 53.0 & 1.15 & 0.44 & 553 \\
RouteLLM~\cite{ong2025routellm}
& 79.2 & 5.03 & 1.34 & 437
& 37.0 & 1.19 & 0.21 & 164
& 56.0 & 2.34 & 0.42 & 475 \\
HSP-Plan~\cite{you2026verifiable}
& 71.4 & 2.58 & 1.14 & 407
& 35.0 & 1.11 & 0.13 & 120
& 54.5 & 1.78 & 0.67 & 393 \\
BRACE~\cite{liu2026replanning}
& 75.8 & 2.81 & 1.37 & 445
& 38.0 & 1.03 & 0.12 & 143
& 58.0 & 1.48 & 0.59 & 451 \\
\hline
\rowcolor{gray!12}
\we (Ours)
% & 78.3 & 2.07 & 0.87 & 330.8
& 86.8 & 3.73 & 1.76 & 416
& 47.0 & 1.26 & 0.27 & 241
& 57.0 & 0.68 & 0.25 & 382 \\
\rowcolor{red!8}
\we (Ours, Fast Mode)
% & 78.3 & 2.07 & 0.87 & 330.8
& 85.8 & 5.60 & 2.98 & \textbf{187}
& 47.0 & 4.94 & 0.38 & \textbf{145}
& 54.0 & 2.36 & 0.89 & \textbf{337} \\
\hline
\end{tabular}
% \begin{tablenotes}
% \scriptsize
% \item[*] Fast Mode: Qwen3.6-35B-A3B with NVFP4 quantization as the local model.
% \end{tablenotes}
\end{threeparttable}
\vspace{-15pt}
\end{table*}

\begin{table}[t]
\centering
\scriptsize
\caption{API cost and episode duration over all episodes,
including failures. Time is measured until success,
termination, or budget exhaustion.}
\vspace{-8pt}
\label{tab:all_cost}
\setlength{\tabcolsep}{3pt}
\renewcommand{\arraystretch}{1}
\begin{tabular}{|l|c|c|c|c|c|c|}
\hline
 & \multicolumn{2}{c|}{Libero-Pro} & \multicolumn{2}{c|}{RoboCasa365} & \multicolumn{2}{c|}{RoboTwin} \\
 \cline{2-7}
Method & Cost(\$) & Time(s) & Cost(\$) & Time(s) & Cost(\$) & Time(s) \\
\hline
Cloud only & 4.06 & 237 & 1.40 & 413 & 3.85 & 769 \\
\hline
\rowcolor{gray!12}
\we (Ours) & 2.10 & 447 & 1.31 & 763 & 1.14 & 746 \\
\rowcolor{red!8}
\we (Ours, Fast Mode) & 3.59 & \textbf{210} & 1.15 & \textbf{397} & 2.58 & \textbf{592} \\
\hline
\end{tabular}
\vspace{-5pt}
\end{table}

\begin{table}[t]
\centering
\caption{Search overhead.
Solved: tasks first succeeding
at each candidate.
Costs include all search trials.}
\vspace{-8pt}
\label{tab:search_progress}
\scriptsize
\setlength{\tabcolsep}{4pt}
\renewcommand{\arraystretch}{1}
\begin{tabular}{|c|cc|cc|cc|}
\hline
& \multicolumn{2}{c|}{Libero-Pro}
& \multicolumn{2}{c|}{RoboCasa365}
& \multicolumn{2}{c|}{RoboTwin} \\
\cline{2-7}
Candidate
& Evaluated & Solved
& Evaluated & Solved
& Evaluated & Solved \\
\hline
$\theta_1$ & 80 & 60 & 50 & 22 & 50 & 26 \\
$\theta_2$ & 20 & 10 & 28 & 5 & 24 & 9 \\
$\theta_3$ & 10 & 6 & 23 & 2 & 15 & 3 \\
$\theta_4$ & 4 & 1 & 21 & 2 & 12 & 3 \\
$\theta_5$ & 3 & 0 & 19 & 1 & 9 & 1 \\
$\theta_6$ & 3 & 2 & 18 & 1 & 8 & 3 \\
% (huangshan 11-15) Libero-Pro: stage-2 call-rule search (seed 2, 80 tasks, c1-c6, stop at first success),
% results/ecc-stage2-rule-search-seed2-p8-20261023 on infini-4090. Calls = GPT-6 calls (343), Qwen worker calls not counted.
\hline
Total & 120 & 79 & 159 & 33 & 118 & 45 \\
\hline
Fallback tasks
& \multicolumn{2}{c|}{1}
& \multicolumn{2}{c|}{17}
& \multicolumn{2}{c|}{5} \\
\hline
Episodes/task
& \multicolumn{2}{c|}{1.50}
& \multicolumn{2}{c|}{3.18}
& \multicolumn{2}{c|}{2.36} \\
\hline
Calls
& \multicolumn{2}{c|}{343}
& \multicolumn{2}{c|}{740}
& \multicolumn{2}{c|}{248} \\
Cost (\$)
& \multicolumn{2}{c|}{302.48}
& \multicolumn{2}{c|}{293.28}
& \multicolumn{2}{c|}{139.71} \\
Cost/task (\$)
& \multicolumn{2}{c|}{3.78}
& \multicolumn{2}{c|}{5.87}
& \multicolumn{2}{c|}{2.79} \\
\hline
Elapsed time (h)
& \multicolumn{2}{c|}{3.5}
& \multicolumn{2}{c|}{6.3}
& \multicolumn{2}{c|}{4.15} \\
Workers
& \multicolumn{2}{c|}{8}
& \multicolumn{2}{c|}{16}
& \multicolumn{2}{c|}{10} \\
\hline
\end{tabular}
\vspace{-15pt}
\end{table}
% RoboCasa365 (xiaotian, 11-10): search s2_full on the H100, 10-26 19:21 to 10-27 01:40 UTC, the search behind Table IV's 40.7 row.
% 50 tasks, seed 11, first-success acceptance, ladder of six configurations; 159 valid episodes (165 launches incl. 6 infrastructure
% relaunches) = 3.18 episodes/task; 33/50 tasks found a successful configuration. Elapsed 6.31 h with 6 RLDX servers on 2 GPUs
% (50 worker slots), so GPU-h = 2 x 6.31 = 12.6; the same episodes run one after another would take 101.6 h.
% API cost (not shown yet, user 11-10: method to be settled): GPT-6 $293.28 + Qwen $80.47 = $379.40 at list price, 740 GPT-6 calls.
% Script: /tmp/s2_search_cost_paper.py on the H100.

\subsection{Overall Performance}
\label{sec:eval_overall}

\textbf{Task success and cloud usage.}
Table~\ref{tab:overall} compares \we with six baselines
on the three benchmarks.
On Libero-Pro, \we achieves the
success rate of 86.8\% while reducing cloud calls
per successful episode from 18.35 to 3.73
($4.9\times$).
On RoboCasa365, its success rate of 47.0\% is within
1.0 percentage point of the cloud-model-only agent,
while cloud calls drop from 12.27 to 1.26
($9.7\times$).
On RoboTwin, it achieves 57.0\% success, within
0.5 percentage points of the cloud-model-only agent,
while reducing cloud calls from 9.51 to 0.68
($14.0\times$).
Cloud reasoning is needed at a small number of
decisions: selective intervention delivers
cloud-level success while the local model handles
the rest.
Among collaboration methods, \we achieves the
highest observed success rate on Libero-Pro and
RoboCasa365.
On Libero-Pro, it improves success over RouteLLM
from 79.2\% to 86.8\% with 25.8\% fewer cloud calls (3.73 versus 5.03).
On RoboTwin, \we matches BRACE's success rate
(57.0\% versus 58.0\%) at 0.68 versus 1.48 cloud calls
per successful episode, a 54.1\% reduction.
% Intervention placement, not invocation frequency,
% drives these gains, as the ablation study shows.

\textbf{API cost and task completion time.}
Relative to cloud-only reasoning, \we reduces API cost
by 53.8\%, 62.5\%, and 89.3\% across the three benchmarks.
On RoboTwin, it also reduces task completion time by
30.9\% and 19.6\% relative to COPE and RouteLLM,
respectively, while achieving higher success.
Avoiding additional generation and routing passes improves
efficiency, although overall latency also depends on
model allocation and the execution trajectory.
As shown in Table~\ref{tab:overall}, on Libero-Pro, overall latency of \we increases because \we require
24.7 decisions on average, compared with 18.35 for cloud-only execution.
Table~\ref{tab:all_cost} shows that \we reduces
API costs when failed episodes
are included, but increases average time
by 88.6\% on Libero-Pro and 84.7\% on RoboCasa365.
Failed episodes involve $1.6\times$ and $2.2\times$
more decisions (local and cloud combined)
than cloud-only execution, respectively, because the local model is less effective
at recognizing when further execution is unlikely
to succeed, prolonging unsuccessful trajectories.
On RoboTwin, failed-episode decision counts remain
similar, and average task completion time decreases slightly.

\begin{figure}[t]
  \centering
  \includegraphics[width=\linewidth]{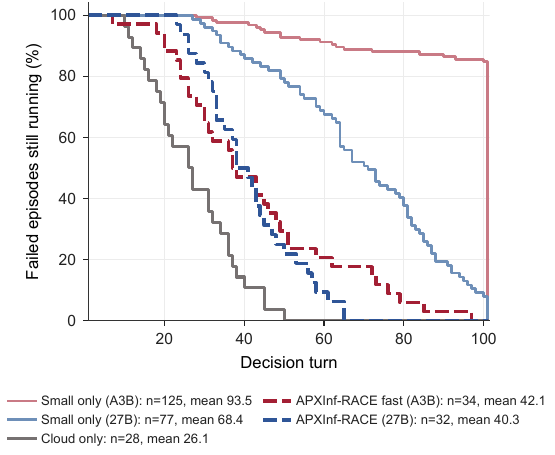}
  \vspace{-18pt}
  \caption{Duration of failed episodes on Libero-Pro: share of the failed episodes of each method that are still running at a given decision turn (80 tasks, three repeats per method; $n$ is the number of failed episodes).}
  \vspace{-5pt}
  \label{fig:turns}
\end{figure}

\textbf{Decision turns.}
End-to-end latency depends on the number of
decisions, their inference latency, and tool-execution time.
Let $N_{\mathrm{local}}$ and $N_{\mathrm{cloud}}$
denote the numbers of local and cloud decisions per episode.
Let $\bar{t}_{\mathrm{local}}$, $\bar{t}_{\mathrm{API}}$,
and $\bar{t}_{\mathrm{tool}}$ denote the average latency
of a local decision, a cloud API call, and tool execution,
respectively.
Assuming sequential execution and one tool invocation
per decision, end-to-end latency is
\begin{equation}
\begin{aligned}
T_{\mathrm{e2e}}
&= N_{\mathrm{local}}\bar{t}_{\mathrm{local}}
 + N_{\mathrm{cloud}}\bar{t}_{\mathrm{API}} \\
&\quad + (N_{\mathrm{local}} + N_{\mathrm{cloud}})
\bar{t}_{\mathrm{tool}}.
\end{aligned}
\label{eq:e2e_latency}
\end{equation}
Fig.~\ref{fig:turns} shows how long failed episodes keep
running.
A small model alone rarely recognizes that an episode is lost:
its failed episodes last 68.4 turns on average with
Qwen3.8-27B and 93.5 turns with Qwen3.6-35B-A3B, where
106 of the 125 failed episodes run into the 100-turn limit,
whereas Cloud only stops after 26.1 turns.
With \we, the cloud model's periodic interventions end failed
episodes after 40.3 turns with the 27B planner and 42.1 turns
in fast mode with the A3B planner, and no episode reaches the limit.
Thus, eliminating cloud calls or accelerating individual
decisions does not guarantee shorter execution:
additional turns incur both reasoning and tool overhead.
This also explains the Libero-Pro and RoboCasa365 results in
Tables~\ref{tab:overall} and~\ref{tab:all_cost}.
With the 27B planner, including failed episodes, \we increases from 237 to 447\,s on Libero-Pro and from 413 to 763\,s on RoboCasa365.
In contrast, \we with fast mode pairs the faster A3B planner
with stronger cloud escalation ($K{=}1$ on selected Libero-Pro suites and cloud routing on the 17 search-unsolved RoboCasa365 tasks), reducing time
to 187\,s / 210\,s on Libero-Pro and 145\,s / 397\,s on RoboCasa365 (successful / all episodes) while retaining 47.0\% success on RoboCasa365 at lower all-episode API cost (\$1.15 vs.\ \$1.40).
These results highlight the need to jointly control
decision count and per-decision latency to translate
reduced cloud dependence into faster execution.

\subsection{Offline and Online Overhead}
\label{sec:eval_overhead}

\textbf{Offline policy construction.}
Table~\ref{tab:search_progress} shows that search requires
1.50-3.18 episodes per task.
The first candidate solves more tasks than all subsequent
candidates combined on each benchmark, concentrating
additional evaluations on harder tasks.
Including failed trials and model initialization,
search costs \$139.71-\$302.48 and completes
in 3.5-6.3 hours across the three benchmarks.

\textbf{Online collaboration overhead.}
We further measure the model inference required for routing
and candidate verification on RoboTwin.
COPE takes 13.00\,s to generate four candidates
and another 6.50\,s for local verification per decision.
Candidate generation may supply the accepted response,
whereas verification adds a separate inference pass.
RouteLLM incurs 10.73\,s for routing before generation.
In contrast, \we uses policy lookup and execution-state
checks, requiring no additional model inference for routing.
% COPE implementation generates four Qwen candidates
% and uses Qwen as a gate.
% Candidate generation takes 13.00\,s per decision,
% followed by 6.50\,s for gate verification.
% Because candidate generation can produce the accepted
% response, we distinguish its cost from the additional
% verification overhead.
% % 
% RouteLLM requires 10.73\,s per routing
% decision before response generation.
% In contrast, \we uses configuration lookup and
% execution-state checks, requiring no additional
% model inference for routing.
% This removes a separate model-based selection
% or verification stage from the execution path.
% The resulting overall latency depends additionally
% on model allocation and the execution trajectory,
% as reflected in Table~\ref{tab:overall}.

\begin{table}[t]
\centering
\scriptsize
\caption{Success rates (\%) of individual cloud interventions.}
\vspace{-8pt}
\label{tab:importance_eval}
\setlength{\tabcolsep}{5pt}
\renewcommand{\arraystretch}{1}
\begin{tabular}{|l|c|c|c|c|}
\hline
Method & Libero-Pro & RoboCasa365 & RoboTwin & $\bar{\Delta}$ \\
\hline
Small model only & 61.7 & 30.0 & 51.0 & -- \\
\hline
% Cloud model only & 78.3 & 46.0 & 57.5 \\
w/ Planning (P) & 75.5 & 39.0 & 54.0 & 8.6 \\
w/ Periodic invocation (PI) & 78.8 & 40.5 & 55.0 & 10.5 \\
w/ Tool-error recovery (T) & 65.4 & 40.0 & 52.0 & 4.9 \\
\hline
w/ P and PI & 83.4 & 42.5 & 56.5 & 13.2 \\
\hline
w/ P, PI and T & 86.8 & 47.0 & 57.0 & 16.0 \\
% (xiaotian 11-18) RoboCasa365 column, measured: run ft_rc_abl (11-16, Infini) for P, PI(K12), T, P+PI(K12) and
% ft_rc_abl_k6_local_r2 (11-18, our local Qwen3.8-27B-FP8 replicas) for PI(K6) and P+PI(K6); seeds 1-2 x 50 tasks.
% Each row is that intervention at its best interval: P 39/100; PI K6 40/99 (K12 38/100); T 40/100; P+PI K6 42/99 (K12 39/100).
% Stall triggers and give-up review are disabled in every single-intervention arm, so each row isolates its own rule.
% T fires no cloud call at all on RoboCasa365 (0 of 100 episodes), so it equals the small model with its own memory.
% Small model only 30/100 keeps Table III's convention (it reads the cloud model's memory); the single-intervention arms
% read the small model's own memory, which is the same input every other RoboCasa365 row of Table III uses.
% Two cells end in .4 because WaffleReheat seed 2 has no valid episode in either K6 arm (7 render retries, scene-level
% render corruption under CPU rendering; the same cell cost COPE a cell on 11-12), so those rows are out of 99.
% Verified /tmp/rc_abl_all_paper.py (H100). Libero-Pro and RoboTwin columns unchanged (jinhao).
\hline
\end{tabular}
\vspace{-8pt}
\end{table}

\begin{table}[t]
\centering
\caption{Comparison of importance-guided and random search.}
\vspace{-8pt}
\label{tab:search_order}
\scriptsize
\setlength{\tabcolsep}{5pt}
\renewcommand{\arraystretch}{1}
\begin{tabular}{|l|l|c|c|c|c|}
\hline
\multirow{2}{*}{Benchmark}
& \multirow{2}{*}{Order}
& \multicolumn{2}{c|}{Search}
& \multicolumn{2}{c|}{Inference} \\
\cline{3-6}
& & Ep./task & Cost (\$) & SR (\%) & Calls/ep. \\
\hline
\multirow{2}{*}{Libero-Pro}
& Random & 1.45 & 290.35 & 86.9 & 3.85 \\
\cline{2-6}
& Importance & 1.50 & 302.48 & 86.8 & 3.73 \\
\hline
\multirow{2}{*}{RoboCasa365}
& Random & 3.36 & 254.75 & 43.0 & 1.30 \\
\cline{2-6}
& Importance & 3.18 & 293.28 & 47.0 & 1.26 \\
\hline
\multirow{2}{*}{RoboTwin}
& Random & 2.14 & 115.43 & 54.5 & 1.28 \\
\cline{2-6}
& Importance & 2.36 & 139.71 & 57.0 & 0.68 \\
\hline
\end{tabular}
\vspace{-5pt}
\end{table}

\subsection{Ablation Study}
\label{sec:eval_ablation}

\textbf{T1: Importance-guided routing search.}
Table~\ref{tab:importance_eval} shows that planning
and periodic invocation provide larger average gains
than tool-error recovery.
Combining all three mechanisms further improves success
across all benchmarks, supporting their complementary roles.
Our random baseline samples five of the 11 non-fallback
configurations without replacement and places the
strongest-intervention configuration last.
Both strategies stop at the first success within six trials.
Table~\ref{tab:search_order} shows that importance-guided
search improves success by 4.0 and 2.5 percentage
points on RoboCasa365 and RoboTwin,
respectively, while reducing cloud calls by 3.1\%
and 46.9\%.
These results support structured candidate selection
and ordering under a limited search budget.
% (xiaotian 11-18) was "at the same search budget" (my sentence from this morning). What is equal is the cap of six candidates
% per task; the realised search cost is not: $293.28 vs $254.75 (RoboCasa365) and $139.71 vs $115.43 (RoboTwin), Table VI.

\begin{figure}[t]
  \centering
  \includegraphics[width=\columnwidth]{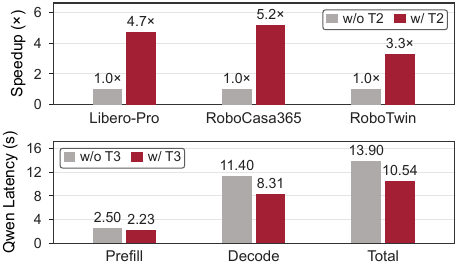}
  \vspace{-8pt}
  \caption{Ablation of T2 (top: search speedup; 48-episode batches under a 48\,GB budget on Libero-Pro and RoboCasa365, full search on RoboTwin) and T3 (bottom: Thor latency).}
  \vspace{-5pt}
  \label{fig:ablation2}
\end{figure}

\textbf{T2: Model-sharing concurrent search.}
Figure~\ref{fig:ablation2} top shows that model sharing
accelerates concurrent search by $4.7\times$, $5.2\times$,
and $3.3\times$ on Libero-Pro, RoboCasa365, and RoboTwin,
respectively.
Under a 48\,GB GPU budget, sharing one resident VLA
across 12 workers over two replicas cuts 48-episode
makespan from 2.91 to 0.62\,h on Libero-Pro ($4.73\times$)
and from 13.63 to 2.63\,h on RoboCasa365 ($5.18\times$,
$6.43\times$ throughput), while RoboTwin search drops
from 13.60 to 4.15\,h ($3.28\times$).
Sharing a resident VLA overlaps inference with cloud API
and environment waits, improving search throughput.

\textbf{T3: Runtime-assisted tool interface compaction.}
Figure~\ref{fig:ablation2} bottom shows the latency breakdown
of Qwen3.8-27B with NVFP4 quantization on Jetson Thor with and without
interface compaction.
Compaction reduces prefill latency by 10.8\%
(from 2.50 to 2.23\,s) and decoding latency by
27.1\% (from 11.40 to 8.31\,s), yielding a
24.2\% reduction in total latency.
Decoding accounts for most of the savings,
highlighting the benefit of delegating redundant
argument generation to the runtime.
Response filtering additionally reduces subsequent
prefill work, improving both stages of local inference.

\subsection{Further Discussion}
% PEAR~\cite{tang2026training} 
% & 45.5 & -- & -- & 667.9
% & -- & -- & -- & --
% & -- & -- & -- & -- \\
% SenseNova~\cite{cai2026has}
\textbf{Comparison with Finetuning Methods.}
We integrate the fine-tuned 27B-scale models from PEAR~\cite{tang2026training} and SenseNova~\cite{cai2026has} into the same Harness-VLA framework used by \we and evaluate all three systems on Libero-Pro.
We retain each baseline's default reasoning effort (high for PEAR and medium for SenseNova).
As shown in Table~\ref{tab:cmp_finetune}, PEAR and SenseNova achieve success rates of 45.5\% and 74.0\%, respectively.
By pairing Qwen3.8-27B with selective GPT-6 Astra assistance, \we achieves 86.8\% success without fine-tuning the local planner, exceeding the two baselines by 41.3 and 12.8 percentage points, respectively.
These results suggest that finetuning alone cannot fully bridge the capability gap between smaller models and GPT-6 Astra, highlighting the value of incorporating a stronger cloud planner.

\begin{table}[t]
\centering
% \scriptsize
\caption{Comparison with finetuned models on Libero-Pro.}
\setlength{\tabcolsep}{3.5pt}
\vspace{-8pt}
\label{tab:cmp_finetune}
\begin{tabular}{|l|c|c|c|c|c|}
\hline
Method & Local Size & SR (\%) & Effort & Time (s) & Finetune\\
\hline
PEAR & 27B & 45.5 & High & 668 & Yes \\
\hline
SenseNova & 27B & 74.0 & Medium & 543 & Yes \\
\hline
\we (Ours) & 27B & 86.8 & None & 416 & No \\
\hline
\end{tabular}
% \vspace{-5pt}
\end{table}

\textbf{Local Latency.} Although Qwen3.8-27B can be deployed on the edge using NVFP4 quantization, its planning latency remains relatively high. 
Using a local model with fewer active parameters offers
a further opportunity to reduce task completion time.
As shown in Table~\ref{tab:further_discussion},
Qwen3.6-35B-A3B reduces local planning latency from
10.54 to 2.69\,s, a $3.9\times$ speedup over Qwen3.8-27B.
With more frequent cloud intervention ($K=1$ on selected
suites), it achieves 85.8\% success, within 1.0 percentage
point of Qwen3.8-27B, but increases cloud calls from
3.73 to 5.60 and API cost from \$1.76 to \$2.98.
This demonstrates a deployment trade-off: faster local
reasoning can retain comparable task success at the
expense of more cloud assistance and higher API cost.

\begin{table}[t]
\centering
% \scriptsize
\begin{threeparttable}
\caption{Comparison of NVFP4 edge planners on Jetson Thor collaborating with GPT-6 Astra on Libero-Pro.}
\setlength{\tabcolsep}{5pt}
\vspace{-8pt}
\label{tab:further_discussion}
\begin{tabular}{|l|c|c|c|c|}
\hline
Edge Model & SR (\%) & Calls & Local Latency (s) & Cost (\$)\\
\hline
Qwen3.8-27B & 86.8 & 3.73 & 10.54 & 1.76 \\
\hline
Qwen3.6-35B-A3B & 82.5 & 3.50 & 2.69 & 1.90 \\
\hline
Qwen3.6-35B-A3B\tnote{1} & 85.8 & 5.60 & 2.69 & 2.98 \\
\hline
\end{tabular}
\begin{tablenotes}
\scriptsize
\item[1] $K$=1 for \texttt{long},
\texttt{long\_swap}, \texttt{goal}, and
\texttt{goal\_swap} suites.
\end{tablenotes}
\end{threeparttable}
% \vspace{-15pt}
\end{table}

% \subsection{Real-robot Trails}
% \todo{add real-world exp (xiaotian)}

\section{Real-world Evaluation}

\begin{figure}[t]
  \centering
  \includegraphics[width=\columnwidth]{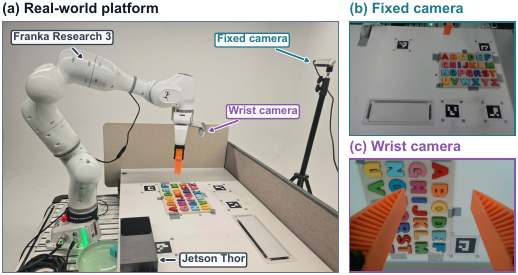}
  \vspace{-10pt}
  \caption{Real-world system. The edge planner, the routing policy, and the tools run on a Jetson Thor that controls a Franka Research 3 arm; the cloud planner is called only for planning, periodic check-ins, and repeated tool errors. Right: the two camera views given to the planners (spelling task).}
  \vspace{-5pt}
  \label{fig:real_sys}
\end{figure}

\subsection{Setup}
Fig.~\ref{fig:real_sys} shows the real-world system.
We deploy \we on a Franka Research 3 arm with a Jetson Thor
as the onboard computer.
The Thor commands the arm through the Franka control interface
and hosts the edge planner, Qwen3.6-35B-A3B (NVFP4) served
on-device (with TensorRT-Edge-LLM~\cite{nvidia_tensorrt_edge_llm}
on the two-cube task and our optimized APXInf~\cite{apxinf} engine on the
spelling task; same-board runtime comparison in
Table~\ref{tab:apxinf_vs_trt} of the Appendix),
together with the routing policy and the perception and motion tools.
A fixed camera and a wrist camera provide the images for every decision.
The cloud planner is GPT-6 Astra, and
\we uses the routing rule $P{=}1$, $K{=}6$, $N{=}3$.
All methods share the same cameras and motion tools,
and each method runs one episode per task.

\subsection{Results}
\label{sec:appendix_real_robot}

\begin{figure*}[t]
  \centering
  \includegraphics[width=\linewidth]{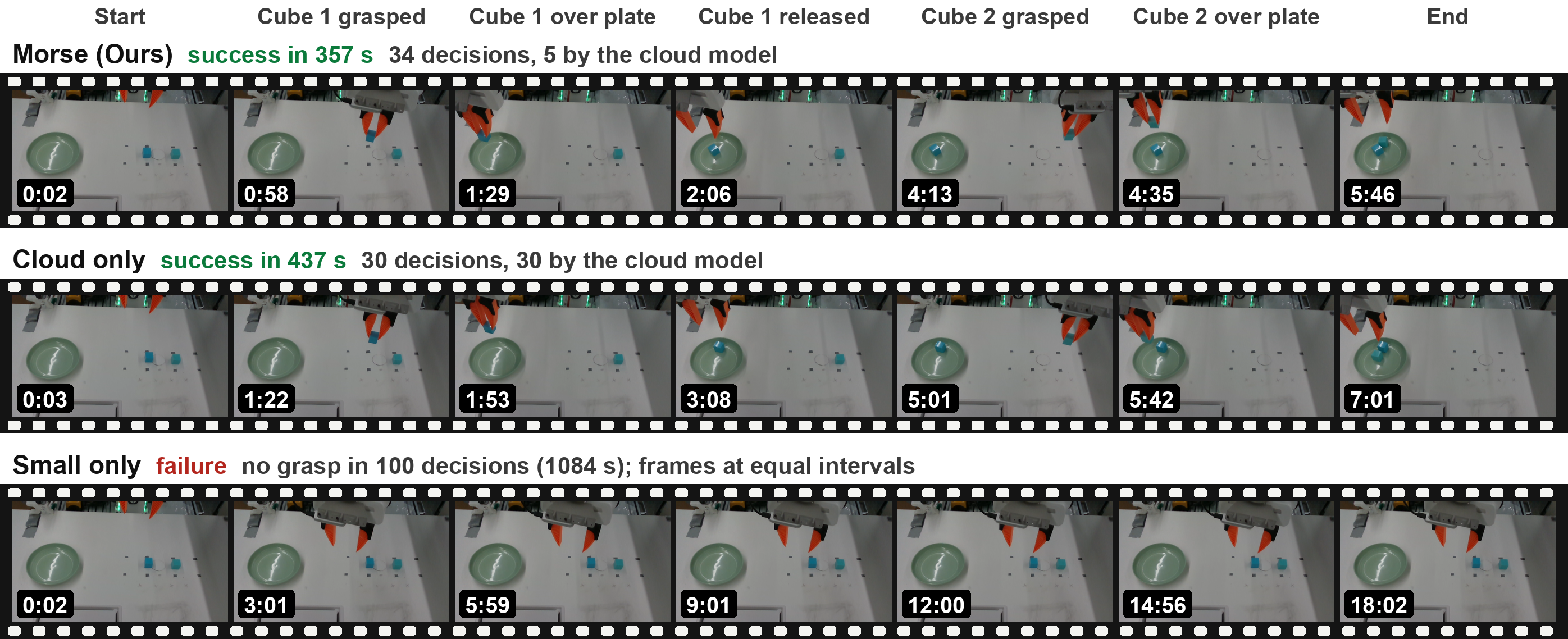}
  \caption{Real-robot comparison on the two-cube task. Columns are the same task milestones in every row; the stamp on each frame is the time elapsed since the episode started. Small only never reaches a milestone, so its frames are sampled at equal intervals.}
  \label{fig:real_cubes}
\end{figure*}

\textbf{Two cubes onto a plate.}
The robot picks two cubes one after another and releases each
on a plate (Fig.~\ref{fig:real_cubes}).
\we completes the task in 357\,s with 34 decisions, of which
only 5 are made by the cloud model.
Cloud only needs 437\,s with 30 cloud decisions, so \we is
18.3\% faster while issuing 6$\times$ fewer cloud calls
and reducing the API cost from \$2.92 to \$0.78.
Small only does not grasp either cube within its
100-decision budget (1084\,s).

\begin{figure*}[t]
  \centering
  \includegraphics[width=\linewidth]{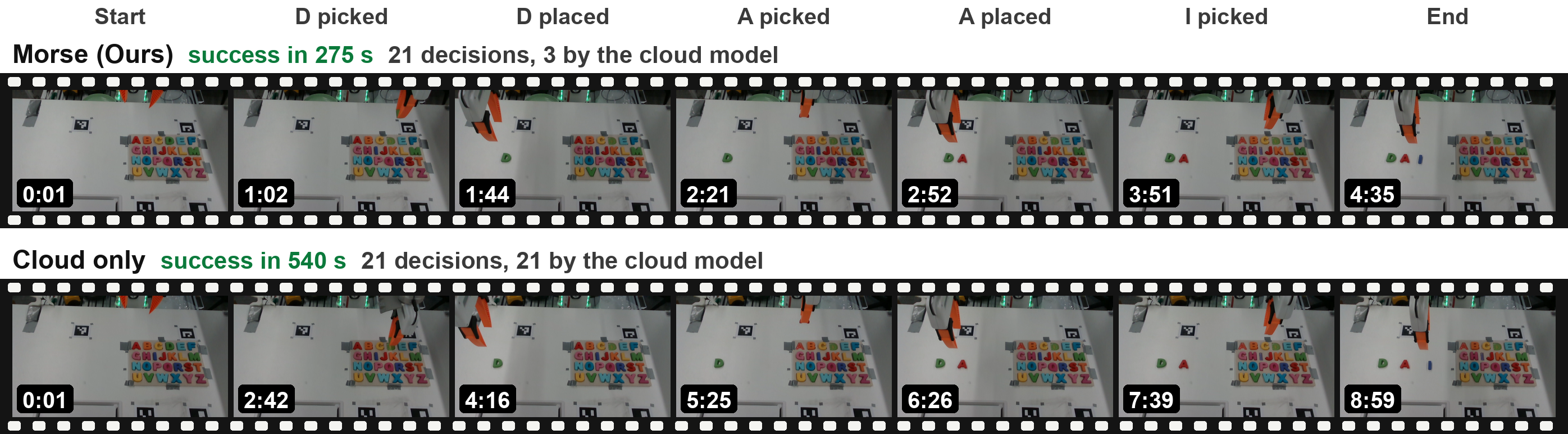}
  \caption{Real-robot comparison on spelling ``DAI''. \we (served with APXInf~\cite{apxinf} on Jetson Thor) finishes the full word at 4:35 (placing the last letter at 4:26), right after Cloud only has placed the first one (4:16).}
  \label{fig:real_spell}
\end{figure*}

\textbf{Spelling a word.}
The robot picks the letters D, A, and I out of a 26-letter
alphabet board and arranges them into the word ``DAI'' on
the table (Fig.~\ref{fig:real_spell}).
Each letter is a thin piece that has to be located on the
crowded board, aligned with the wrist camera, lifted out of
its slot, and placed at the correct position in the word.
\we completes the task in 275\,s with 21 decisions, 3 of
them by the cloud model, whereas Cloud only needs 540\,s
with 21 cloud decisions.
\we is therefore 1.96$\times$ faster (49.1\% lower end-to-end
latency) with 7$\times$ fewer cloud calls, and the API cost
drops from \$2.15 to \$0.09.
The robot motion time is almost identical in the two episodes
(171\,s and 176\,s); 257\,s of the 265\,s saved come from
model inference (94\,s versus 351\,s), because the onboard
APXInf planner takes 3.0\,s per decision and the cloud planner
16.7\,s (15\,s faster end-to-end than serving the same model
with TensorRT-Edge-LLM on the identical Thor board, 275\,s
versus 290\,s).

\begin{table}[t]
\centering
\caption{Real-world results on two manipulation tasks.
Time denotes end-to-end execution time.}
\label{tab:real_world}
\small
\setlength{\tabcolsep}{3pt}
\begin{tabular}{|l|c|c|c|c|c|}
\hline
Method & Success & Decisions & Cloud & Time (s) & Cost (\$) \\
\hline
\multicolumn{6}{|c|}{\textit{Task: Two cubes onto a plate}} \\
\hline
Small only & No  & 100 & 0  & 1084 & 0 \\
\hline
Cloud only & Yes & 30  & 30 & 437  & 2.92 \\
\hline
\we (Ours)        & Yes & 34  & 5  & 357  & 0.78 \\
\hline
\multicolumn{6}{|c|}{\textit{Task: Spelling ``DAI''}} \\
\hline
Cloud only & Yes & 21 & 21 & 540 & 2.15 \\
\hline
\we (Ours) & Yes & 21 & 3  & 275 & 0.09 \\
\hline
\end{tabular}
\end{table}

\section{Conclusion and Limitations}
\label{sec:conclusion}

% We presented \we, a framework for reducing the deployment
% cost of robot-use agents through efficient edge-cloud
% collaboration.
% By jointly addressing policy construction, online routing,
% and local overhead, \we translates selective
% cloud assistance into practical cost and latency benefits.
% Our results demonstrate that capable embodied execution
% need not rely on continuous access to large cloud models:
% lightweight execution rules and runtime support can make
% more effective use of both local and cloud intelligence, bringing
% capable robot-use agents into resource-constrained,
% real-world deployment.
% (xiaotian 11-18) Closing two sentences rewritten to end on the result (the conclusion item of the 11-18 wording audit).
% 14.0x = RoboTwin 9.51 -> 0.68 calls; 89.3% = RoboTwin $2.33 -> $0.25; both read off Table III and already in the abstract.
% "cloud-level": Ours vs Cloud only 78.3/78.3 (Libero-Pro), 47.0/48.0 (RoboCasa365), 57.0/57.5 (RoboTwin).
% "most of the cloud cost": 87.8% / 62.5% / 89.3% lower API cost per successful episode (Table III as it stands).
% Previous wording, to restore if preferred: "Experiments across three embodied benchmarks show that \we improves the
% trade-off between task success and cloud API usage. These findings suggest that selective cloud reasoning, coupled with
% efficient system design, offers a practical path toward lowering the deployment costs of robot-use agents." 

In this paper, we introduced \we, a low‑overhead edge‑cloud collaborative inference framework for robot‑use agents (RUA), to address the practical barriers of deploying foundation‑model‑driven robot systems onto resource‑limited edge platforms.
Cloud‑only robot-use agents bring strong generalization for complex manipulation tasks, yet suffer from prohibitive monetary API expenditure and long wall‑clock end‑to‑end latency caused by frequent remote reasoning invocations.
Existing local‑cloud model‑collaboration paradigms primarily focus on cutting cloud API costs, while largely ignoring end‑to‑end latency constraints under closed‑loop robotic interaction.
A key insight emphasized in this work is that simply shifting computation from cloud to edge hardware cannot guarantee speedup: large vision‑language‑action models running on embedded devices such as NVIDIA Jetson Thor can take more time per reasoning decision than calling remote cloud‑hosted large‑model APIs.
This counter‑intuitive finding motivates our joint optimization target: preserving high manipulation success rates, while simultaneously reducing both cloud monetary cost and overall reasoning latency for robot-use agents.

Our current implementation still contains notable limitations.
The importance‑guided routing search requires environment interaction episodes for each individual task to obtain suitable intervention configurations, which introduces non‑negligible offline search cost for large‑scale unseen‑task sets.
Therefore, direct zero‑shot generalization to entirely novel manipulation scenarios without any prior rollout remains challenging.
Moreover, the latency‑cost‑success tradeoff depends heavily on the capability and quantization quality of deployed off‑the‑shelf pre‑trained edge model. This highlights the need for more capable and low‑latency edge models to lift the baseline intelligence level of RUA across resource‑limited platforms.
For future directions, we embrace hardware-software co-design as our overarching principle to push the real-time boundary of edge-cloud RUA.
First, we aim to explore compact yet capable edge models such as A3B-scale variants, since our empirical results indicate that 27B dense models still fall short of the stringent real-time requirements for closed-loop robotic manipulation.
Second, we will adopt task-specialized training schemes to shrink the input and output token footprint of the RUA, reducing prefill and decoding latency for local inference.
Together, these algorithmic advances will be co‑tailored for robot edge accelerators, to fully unlock the latency potential of edge‑deployed RUA.

%                                   % the textheight of the last page by a suitable amount.
%                                   % This command does not take effect until the next page
%                                   % so it should come on the page before the last. Make
%                                   % sure that you do not shorten the textheight too much.

%%%%%%%%%%%%%%%%%%%%%%%%%%%%%%%%%%%%%%%%%%%%%%%%%%%%%%%%%%%%%%%%%%%%%%%%%%%%%%%%

%%%%%%%%%%%%%%%%%%%%%%%%%%%%%%%%%%%%%%%%%%%%%%%%%%%%%%%%%%%%%%%%%%%%%%%%%%%%%%%%

%%%%%%%%%%%%%%%%%%%%%%%%%%%%%%%%%%%%%%%%%%%%%%%%%%%%%%%%%%%%%%%%%%%%%%%%%%%%%%%%

%%%%%%%%%%%%%%%%%%%%%%%%%%%%%%%%%%%%%%%%%%%%%%%%%%%%%%%%%%%%%%%%%%%%%%%%%%%%%%%%

\bibliographystyle{IEEEtran}
\bibliography{ref}

% \onecolumn
\newpage
\section*{Appendix}

\subsection{Multi-Task Robotic Whiteboard Drawing (Zero-Macro End-to-End Evaluation)}
\label{sec:appendix_whiteboard}

To evaluate whether \we generalizes beyond pick-and-place VLA tasks to open-ended, visually grounded geometric manipulation, we construct a four-task robotic whiteboard drawing benchmark in MuJoCo.
A 7-DoF Franka FR3 arm operates beside a 5-color magnetic marker rack (yellow, green, blue, brown, black), a felt eraser, and a 4-tag ArUco-calibrated easel.
Crucially, the action interface exposes no pre-baked shape templates or drawing macros: planners emit only explicit normalized polyline coordinates (\texttt{draw\_strokes}), rectangular erasure bounds (\texttt{erase\_region}), or termination (\texttt{finish}).
Every stroke is executed via damped least-squares inverse kinematics at a physical tip velocity of $0.065\,\text{m/s}$, including marker pickup, dock return, and contact lift/dip transitions.

The benchmark spans four distinct visual domains: two stylized portraits (\emph{Stylized Mona Lisa} and \emph{Stylized Pearl Earring}), one botanical sketch (\emph{Sunflower Sketch}), and one structured typographic emblem (\emph{Lab Emblem Badge}).
Each episode runs for at most 7 closed-loop turns under \we in fast mode (Qwen3.6-35B-A3B paired with GPT-6 Astra), compared against Small-Only (Qwen3.6-35B-A3B) and Cloud-Only (GPT-6 Astra).
We report end-to-end (E2E) task completion time (physical robot execution plus local and cloud VLM reasoning time), cloud API cost, and a blinded visual similarity score (0--100) comparing each rendered whiteboard against the target reference.

\begin{figure*}[t]
  \centering
  \includegraphics[width=0.96\linewidth]{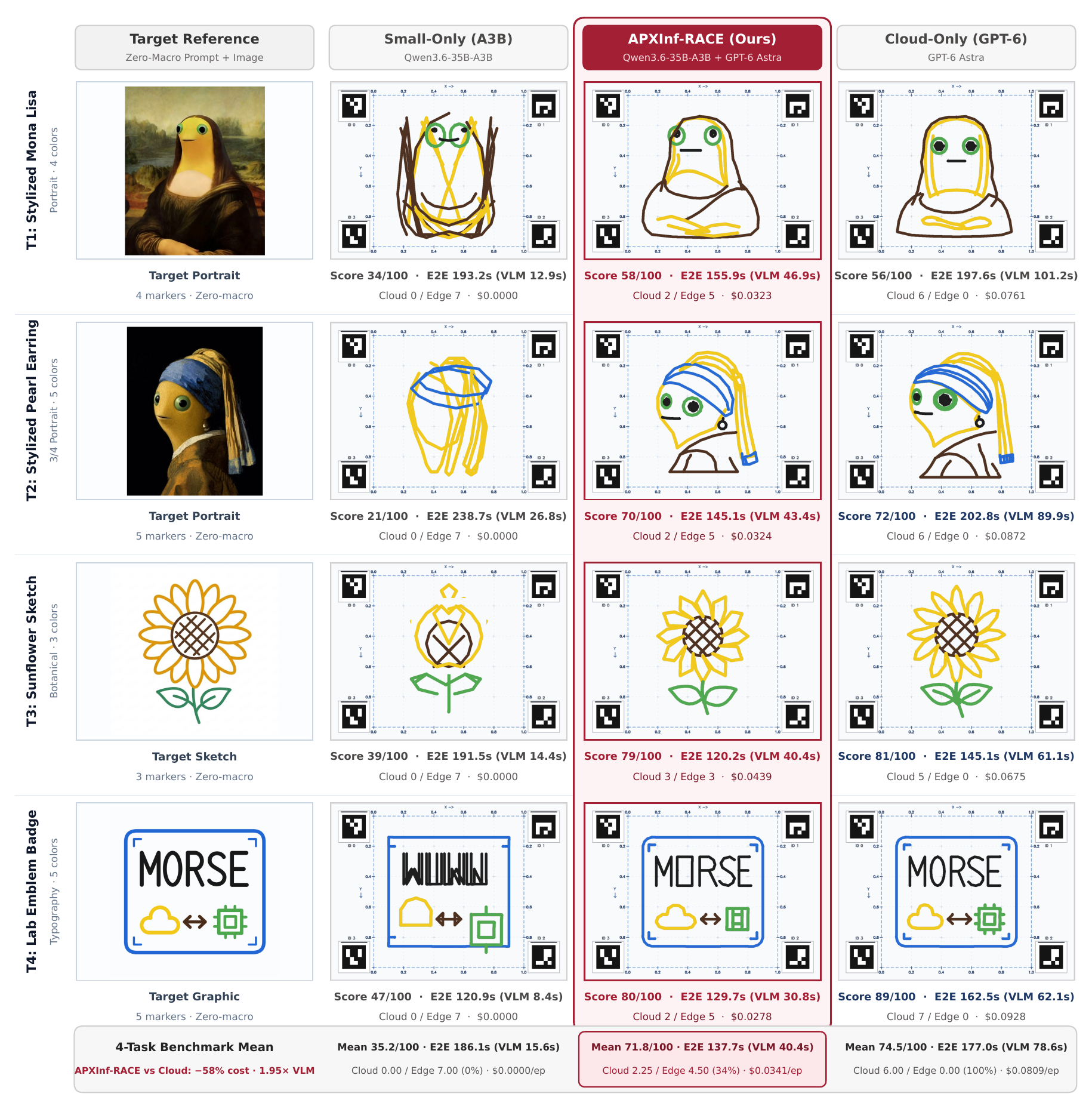}
  \caption{Qualitative comparison on the 4-task zero-macro Franka FR3 whiteboard drawing benchmark. Each row shows the target reference alongside final boards drawn by Small-Only (Qwen3.6-35B-A3B), \we in fast mode (Qwen3.6-35B-A3B with GPT-6 Astra), and Cloud-Only (GPT-6 Astra), together with blinded visual similarity scores, end-to-end completion times (physical execution + VLM reasoning time), call splits, and API costs.}
  \label{fig:whiteboard_multitask}
\end{figure*}

Fig.~\ref{fig:whiteboard_multitask} and Table~\ref{tab:whiteboard_multitask} present qualitative and quantitative results across all four tasks.
Small-Only loses global spatial structure on every task (mean visual score $35.25/100$, e.g., distorted portrait contours and illegible ``\texttt{WUWU}'' lettering on the badge) and paradoxically incurs the longest E2E time ($186.1\,\text{s}$) because erratic trajectories trigger redundant strokes ($21.5$/ep) and erasures ($0.5$/ep).
With \we, collaborative edge-cloud execution raises mean visual fidelity by $+36.5$ points to $71.75/100$---within $2.75$ points of Cloud-Only ($74.50/100$) and outperforming it on \emph{Stylized Mona Lisa} ($58$ vs.\ $56$)---while cutting cloud calls by $62.5\%$ ($2.25$ vs.\ $6.00$), cloud API cost by $57.8\%$ (\$0.0341 vs.\ \$0.0809/ep), VLM reasoning time by $1.95\times$ ($40.4\,\text{s}$ vs.\ $78.6\,\text{s}$), and total E2E completion time by $1.29\times$ ($137.7\,\text{s}$ vs.\ $177.0\,\text{s}$).

\begin{table}[t]
\centering
\caption{Quantitative results on the 4-task zero-macro FR3 whiteboard drawing benchmark. E2E Time equals physical arm motion plus VLM reasoning time.}
\vspace{-6pt}
\label{tab:whiteboard_multitask}
\scriptsize
\setlength{\tabcolsep}{3.2pt}
\renewcommand{\arraystretch}{1.08}
\begin{threeparttable}
\begin{tabular}{|l|c|c|c|c|c|}
\hline
Method & Score\tnote{*}\,$\uparrow$ & E2E(s) $\downarrow$ & VLM(s) $\downarrow$ & C/L & Cost(\$) $\downarrow$ \\
\hline
\multicolumn{6}{|l|}{\cellcolor{gray!12}\textbf{T1: Stylized Mona Lisa} {\tiny(Portrait, 4 colors)}} \\
\hline
Small-Only {\tiny(A3B)} & 34 & 193.2 & 12.9 & 0/7 & 0.0000 \\
\rowcolor{red!8}\we (Ours) & \textbf{58} & \textbf{155.9} & 46.9 & 2/5 & 0.0323 \\
Cloud-Only {\tiny(GPT-6)} & 56 & 197.6 & 101.2 & 6/0 & 0.0761 \\
\hline
\multicolumn{6}{|l|}{\cellcolor{gray!12}\textbf{T2: Stylized Pearl Earring} {\tiny(3/4 Portrait, 5 colors)}} \\
\hline
Small-Only {\tiny(A3B)} & 21 & 238.7 & 26.8 & 0/7 & 0.0000 \\
\rowcolor{red!8}\we (Ours) & 70 & \textbf{145.1} & 43.4 & 2/5 & 0.0324 \\
Cloud-Only {\tiny(GPT-6)} & \textbf{72} & 202.8 & 89.9 & 6/0 & 0.0872 \\
\hline
\multicolumn{6}{|l|}{\cellcolor{gray!12}\textbf{T3: Sunflower Sketch} {\tiny(Botanical, 3 colors)}} \\
\hline
Small-Only {\tiny(A3B)} & 39 & 191.5 & 14.4 & 0/7 & 0.0000 \\
\rowcolor{red!8}\we (Ours) & 79 & \textbf{120.2} & 40.4 & 3/3 & 0.0439 \\
Cloud-Only {\tiny(GPT-6)} & \textbf{81} & 145.1 & 61.1 & 5/0 & 0.0675 \\
\hline
\multicolumn{6}{|l|}{\cellcolor{gray!12}\textbf{T4: Lab Emblem Badge} {\tiny(Typography, 5 colors)}} \\
\hline
Small-Only {\tiny(A3B)} & 47 & \textbf{120.9} & 8.4 & 0/7 & 0.0000 \\
\rowcolor{red!8}\we (Ours) & 80 & 129.7 & 30.8 & 2/5 & 0.0278 \\
Cloud-Only {\tiny(GPT-6)} & \textbf{89} & 162.5 & 62.1 & 7/0 & 0.0928 \\
\hline
\hline
\multicolumn{6}{|l|}{\cellcolor{gray!18}\textbf{4-Task Benchmark Mean}} \\
\hline
Small-Only {\tiny(A3B)} & 35.25 & 186.1 & 15.6 & 0.00/7.00 & 0.0000 \\
\rowcolor{red!8}\textbf{\we (Ours)} & 71.75 & \textbf{137.7} & 40.4 & 2.25/4.50 & 0.0341 \\
Cloud-Only {\tiny(GPT-6)} & \textbf{74.50} & 177.0 & 78.6 & 6.00/0.00 & 0.0809 \\
\hline
\end{tabular}
\begin{tablenotes}
\scriptsize
\item[*] Blinded visual similarity (0--100) scored by GPT-6 Astra from target and final canvas without method labels. C/L: Cloud/Local calls.
\end{tablenotes}
\end{threeparttable}
\vspace{-6pt}
\end{table}

% \clearpage
\subsection{Long-Horizon Dual-Arm Robotic Chemistry Lab}
\label{sec:appendix_chemistry}

To further evaluate \we on long-horizon bimanual scientific manipulation with visual-colorimetric and safety constraints, we construct a three-task dual-arm wet-chemistry benchmark in MuJoCo.
Two 7-DoF Franka FR3 arms operate side-by-side over an automated benchtop workstation: the left arm handles sample flasks, unlabeled mystery vessels, a glass pH electrode probe, magnetic hotplate stirrer controls, beaker stabilization, and waste rinsing, while the right arm dispenses six reagents (0.1\,M HCl, 0.1\,M NaOH, Universal Indicator, 0.1\,M $\mathrm{CuSO_4}$, Reductant~B, and DI water) via continuous dual-arm damped least-squares inverse kinematics.
All planners share seven physical tools (\texttt{dispense\_reagent}, \texttt{transfer\_liquid}, \texttt{measure\_ph}, \texttt{set\_hotplate}, \texttt{wait\_and\_observe}, \texttt{discard\_and\_rinse}, and \texttt{finish}) coupled to a quantitative acid-base stoichiometry, Universal Indicator RGB colorimetric, and thermal $\mathrm{Cu_2O}$ reduction engine.
Liquid colors and reaction progress are never leaked in text tool outputs; agents must visually inspect dual-camera images (comparing live beaker colors against the pH reference bar and target swatch on the benchtop console) and read explicit pH/temperature probes.

The benchmark comprises three 18--20 turn protocols:
(1)~\emph{T1: Acid-Base Titration}, transferring an unknown strong-acid sample into the central reaction beaker and neutralizing it with indicator and continuous stirring to pH~$6.85$--$7.15$ (emerald green) before parking the stirrer;
(2)~\emph{T2: Mystery Reagent ID}, testing two unlabeled colorless acid/base flasks in diagnostic beakers with indicator, visually identifying the strong acid, selectively transferring only the acid to the reaction beaker, and neutralizing it to pH~$6.85$--$7.15$; and
(3)~\emph{T3: Thermal $\mathrm{Cu_2O}$ Synthesis}, preparing an alkaline $\mathrm{Cu(II)}$ reduction mixture without indicator contamination, heating strictly inside the $65$--$80\,^\circ\text{C}$ safety window (avoiding scorching above $85\,^\circ\text{C}$) until the suspension visually matches the brick-gold target swatch, and shutting off heating and stirring.
We evaluate \we in fast mode (Qwen3.6-35B-A3B with GPT-6 Astra) against Small-Only (Qwen3.6-35B-A3B) and Cloud-Only (GPT-6 Astra), reporting unnormalized end-to-end wall-clock time (dual-arm physical execution plus live local/cloud VLM latency), cloud API cost, and strict binary pass rate / 0--100 protocol score.

\begin{figure*}[t]
  \centering
  \includegraphics[width=0.96\linewidth]{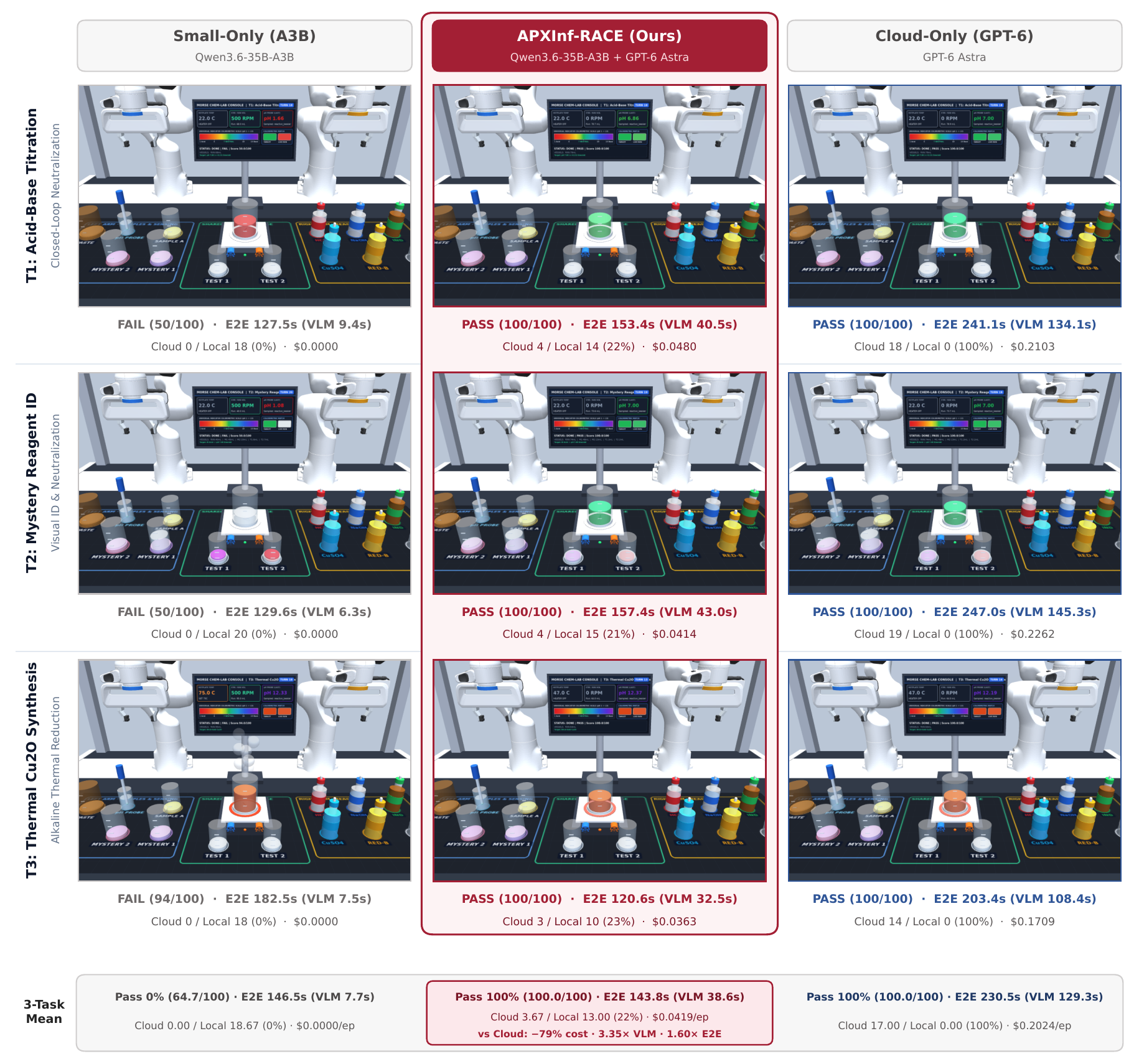}
  \caption{Qualitative and quantitative comparison on the 3-task long-horizon dual-arm Franka FR3 chemistry lab benchmark. Each row shows the final close-up workstation state (vessels and live digital console) achieved by Small-Only (Qwen3.6-35B-A3B), \we in fast mode (Qwen3.6-35B-A3B with GPT-6 Astra), and Cloud-Only (GPT-6 Astra), alongside binary pass/score outcomes, live wall-clock E2E and VLM times, call splits, and API costs.}
  \label{fig:chem_multitask}
\end{figure*}

Fig.~\ref{fig:chem_multitask} and Table~\ref{tab:chem_multitask} summarize all three tasks.
Small-Only fails every protocol ($0/3$ pass, mean score $64.7/100$), stalling at strongly acidic crimson in T1 (pH~$1.66$), omitting indicator and failing to converge in T2 (pH~$1.08$), and leaving the $75\,^\circ\text{C}$ hotplate active at termination in T3.
In contrast, \we achieves $3/3$ pass ($100.0/100$), matching Cloud-Only's full protocol fidelity while reducing cloud calls by $78.4\%$ ($3.67$ vs.\ $17.00$), cloud API cost by $79.3\%$ (\$0.0419 vs.\ \$0.2024/ep), VLM waiting time by $3.35\times$ ($38.6\,\text{s}$ vs.\ $129.3\,\text{s}$), and end-to-end wall-clock time by $1.60\times$ ($143.8\,\text{s}$ vs.\ $230.5\,\text{s}$, finishing $83$--$90\,\text{s}$ faster than Cloud-Only on every task).

\begin{table}[t]
\centering
\caption{Quantitative results on the 3-task dual-arm FR3 chemistry lab benchmark (unnormalized live wall-clock E2E and VLM times).}
\vspace{-6pt}
\label{tab:chem_multitask}
\scriptsize
\setlength{\tabcolsep}{2.8pt}
\renewcommand{\arraystretch}{1.08}
\begin{threeparttable}
\begin{tabular}{|l|c|c|c|c|c|}
\hline
Method & Pass (Score)\tnote{*}\,$\uparrow$ & E2E(s) $\downarrow$ & VLM(s) $\downarrow$ & C/L & Cost(\$) $\downarrow$ \\
\hline
\multicolumn{6}{|l|}{\cellcolor{gray!12}\textbf{T1: Acid-Base Titration} {\tiny(Closed-Loop Neutralization)}} \\
\hline
Small-Only {\tiny(A3B)} & FAIL (50) & 127.5 & 9.4 & 0/18 & 0.0000 \\
\rowcolor{red!8}\we (Ours) & \textbf{PASS (100)} & \textbf{153.4} & 40.5 & 4/14 & 0.0480 \\
Cloud-Only {\tiny(GPT-6)} & PASS (100) & 241.1 & 134.1 & 18/0 & 0.2103 \\
\hline
\multicolumn{6}{|l|}{\cellcolor{gray!12}\textbf{T2: Mystery Reagent ID} {\tiny(Visual ID \& Neutralization)}} \\
\hline
Small-Only {\tiny(A3B)} & FAIL (50) & 129.6 & 6.3 & 0/20 & 0.0000 \\
\rowcolor{red!8}\we (Ours) & \textbf{PASS (100)} & \textbf{157.4} & 43.0 & 4/15 & 0.0414 \\
Cloud-Only {\tiny(GPT-6)} & PASS (100) & 247.0 & 145.3 & 19/0 & 0.2262 \\
\hline
\multicolumn{6}{|l|}{\cellcolor{gray!12}\textbf{T3: Thermal $\mathrm{Cu_2O}$ Synthesis} {\tiny(Alkaline Thermal Reduction)}} \\
\hline
Small-Only {\tiny(A3B)} & FAIL (94) & 182.5 & 7.5 & 0/18 & 0.0000 \\
\rowcolor{red!8}\we (Ours) & \textbf{PASS (100)} & \textbf{120.6} & 32.5 & 3/10 & 0.0363 \\
Cloud-Only {\tiny(GPT-6)} & PASS (100) & 203.4 & 108.4 & 14/0 & 0.1709 \\
\hline
\hline
\multicolumn{6}{|l|}{\cellcolor{gray!18}\textbf{3-Task Benchmark Mean}} \\
\hline
Small-Only {\tiny(A3B)} & 0\% (64.7) & 146.5 & 7.7 & 0.00/18.67 & 0.0000 \\
\rowcolor{red!8}\textbf{\we (Ours)} & \textbf{100\% (100.0)} & \textbf{143.8} & 38.6 & 3.67/13.00 & 0.0419 \\
Cloud-Only {\tiny(GPT-6)} & 100\% (100.0) & 230.5 & 129.3 & 17.00/0.00 & 0.2024 \\
\hline
\end{tabular}
\begin{tablenotes}
\scriptsize
\item[*] Strict binary pass requires all stoichiometry, colorimetric, probe verification, and hotplate safety checks. Bold E2E marks the fastest passing planner. C/L: Cloud/Local calls.
\end{tablenotes}
\end{threeparttable}
\vspace{-6pt}
\end{table}

% \clearpage
\subsection{On-Device Edge Serving on Jetson Thor: APXInf vs.\ TensorRT-Edge-LLM}
\label{sec:appendix_apxinf}

To validate that our open-source edge serving engine (\texttt{APXInf}) matches or exceeds commercial edge runtimes under closed-loop multimodal robotic workloads, we conduct a strict same-board comparison on NVIDIA Jetson Thor (L4T R39.2, CUDA 13.0) against TensorRT-Edge-LLM~0.12.0 with 3-step multi-token prediction (MTP), both serving the identical \texttt{Qwen3.6-35B-A3B-NVFP4} checkpoint with FP8 dynamic KV cache and greedy 3-step MTP decoding.

\textbf{Key multimodal serving optimizations.}
Profiling closed-loop visual manipulation trajectories on Jetson Thor exposed two dominant bottlenecks in default vision-language serving: (1)~elementwise reference vision kernels stalling single-image prefill at $\sim$3.1\,s, and (2)~row-wise scalar fallback during multimodal MTP verification limiting decode throughput to $\sim$45\,tok/s (64--72\,ms/round).
Switching the vision tower to Tensor Core BF16 GEMM and FlashAttention-2 (with flexible norm/axial-RoPE numerics), restoring batched 4-row multimodal MTP verification with persistent projection sessions and LM-head shortlists, configuring image patch budgets to avoid mid-episode dynamic downscaling and preserve cross-turn image/KV prefix caches, and adding two-stage KV-reusing forced \texttt{<tool\_call>} continuation for \texttt{tool\_choice="required"} eliminates both bottlenecks while retaining full fallback flags.

\textbf{Same-board performance and physical FR3 deployment.}
Table~\ref{tab:apxinf_vs_trt} summarizes strict same-board benchmarks (steady-state \texttt{AUTOTUNE=0}) and live physical FR3 deployment.
On Jetson Thor, optimized APXInf cuts single-image cold TTFT by $12.6\times$ (from 3,127\,ms to 247.7\,ms median, $n{=}41$), accelerates multimodal MTP steps to 23.8--28.3\,ms/round (versus 29.5\,ms/round for TensorRT-Edge-LLM), and outperforms TensorRT-Edge-LLM across all five real-robot camera query categories (\texttt{desc}, \texttt{pix}, \texttt{held}, \texttt{both}, \texttt{plan}), all cold prose decode lengths (92.8--110.1 vs.\ 86.6--96.2\,tok/s across 0.9K--29.5K tokens), and long-context multi-image episode replay (on the 16-image, 54.2K-token turn \texttt{t34} with identical 1,098 output tokens, APXInf finishes in 9.51\,s versus 12.33\,s, a $1.30\times$ speedup).
On the physical Franka FR3 spelling task (``DAI''), APXInf completes the full episode in 275\,s (94\,s model time, 3.0\,s per local decision, \$0.09 API cost) versus 290\,s on TensorRT-Edge-LLM (107\,s model time, 3.1\,s/decision) and 540\,s for Cloud-Only (351\,s model time, \$2.15).
Live on-device serving of APXInf on Jetson Thor for the whiteboard drawing (133.3--164.5\,s E2E vs.\ 145.1--202.8\,s Cloud-Only) and chemistry lab protocols (1.63\,s mean local latency, 30/30 valid tool calls with forced continuation) likewise confirms real on-device wall-clock speedups over cloud-only execution.

\textbf{Multimodal numerical fidelity.}
Across 1,200 teacher-forced next-token steps over 34 real FR3 camera prompts, optimized APXInf matches TensorRT-Edge-LLM~0.12.0 at 90.75\% Top-1 agreement (1,089/1,200), 99.73\% high-confidence ($p{\ge}0.9$) agreement (747/749), and 0.9728 mean probability cosine similarity (0.99992 median)---exceeding TensorRT-Edge-LLM's own run-to-run repeatability (90.3\% Top-1, 0.967 cosine).
Direct comparison against APXInf's reference vision kernels yields 0.9983 vision-merger cosine similarity, 94.25\% Top-1 / 99.86\% high-confidence agreement, and 34/34 (100\%) greedy decode determinism.

\begin{table}[t]
\centering
\caption{Strict same-board Jetson Thor comparison of optimized APXInf versus TensorRT-Edge-LLM~0.12.0+MTP (\texttt{Qwen3.6-35B-A3B-NVFP4}, FP8 KV cache, 3-step MTP greedy).}
\vspace{-6pt}
\label{tab:apxinf_vs_trt}
\scriptsize
\setlength{\tabcolsep}{2.4pt}
\renewcommand{\arraystretch}{1.08}
\begin{tabular}{|l|c|c|c|}
\hline
Workload (Same Thor Board) & APXInf (Opt) & TRT 0.12+MTP & Gain \\
\hline
\multicolumn{4}{|l|}{\cellcolor{gray!12}\textbf{Microbenchmarks \& Multi-Image Replay}} \\
\hline
Cold decode (0.9K--29.5K) & \textbf{92.8--110.1} t/s & 86.6--96.2 t/s & 1.07--1.14$\times$ \\
MTP step (\texttt{cases}/\texttt{ep}) & \textbf{23.8 / 28.3}\,ms & 29.5\,ms & 1.04--1.24$\times$ \\
Cam \texttt{desc}/\texttt{pix} (1 img) & \textbf{0.70 / 0.64}\,s & 1.16 / 1.17\,s & 1.66--1.83$\times$ \\
Cam \texttt{held}/\texttt{both} (1--2 imgs) & \textbf{0.41 / 0.46}\,s & 0.42 / 0.71\,s & 1.02--1.54$\times$ \\
Cam \texttt{plan} (2 imgs, cold) & \textbf{1.82}\,s & 2.40\,s & 1.32$\times$ \\
Replay \texttt{t07} (3 imgs, 31.8K) & \textbf{3.84}\,s & 8.54\,s & 2.23$\times$ \\
Replay \texttt{t32} (15 imgs, 51.6K) & \textbf{9.38}\,s & 12.65\,s & 1.35$\times$ \\
Replay \texttt{t34} (16 imgs, 54.2K) & \textbf{9.51}\,s & 12.33\,s & 1.30$\times$ \\
\hline
\multicolumn{4}{|l|}{\cellcolor{gray!12}\textbf{Physical Franka FR3 Deployment (Spelling ``DAI'', \we)}} \\
\hline
Local decision (mean) & \textbf{3.0}\,s & 3.1\,s & 1.03$\times$ \\
Model inference time & \textbf{94}\,s & 107\,s & 1.14$\times$ \\
End-to-end time & \textbf{275}\,s & 290\,s & 1.05$\times$ \\
\hline
\end{tabular}
\vspace{-6pt}
\end{table}

\subsection{Repeated Grasp Attempts in Failed Episodes}
\label{sec:appendix_retry}

For RoboCasa365 and RoboTwin, the appendix presents
one repeat over two evaluation seeds, comprising
100 episodes per method, rather than the full
200-episode evaluation reported in the main tables.
The failed-episode timelines and duration statistics
are computed from this subset.
This exclusion applies only to the appendix analysis.

\begin{figure*}[t]
  \centering
  \includegraphics[width=\linewidth]{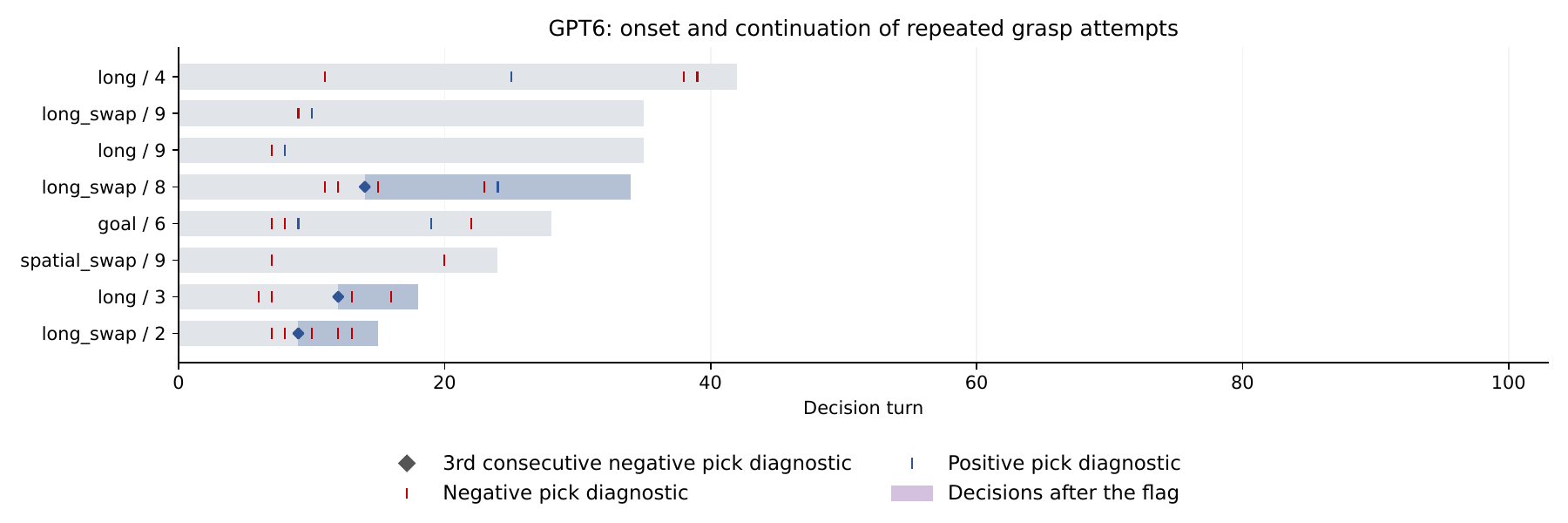}
  \caption{Failed Libero-Pro episodes of Cloud only (GPT-6 Astra). Each bar is one failed episode; ticks mark the pick diagnostics returned by the grasp skill, the diamond marks the third consecutive negative diagnostic, and the shaded span covers the decisions made after it.}
  \label{fig:retry_gpt6}
\end{figure*}

\begin{figure*}[t]
  \centering
  \includegraphics[width=\linewidth]{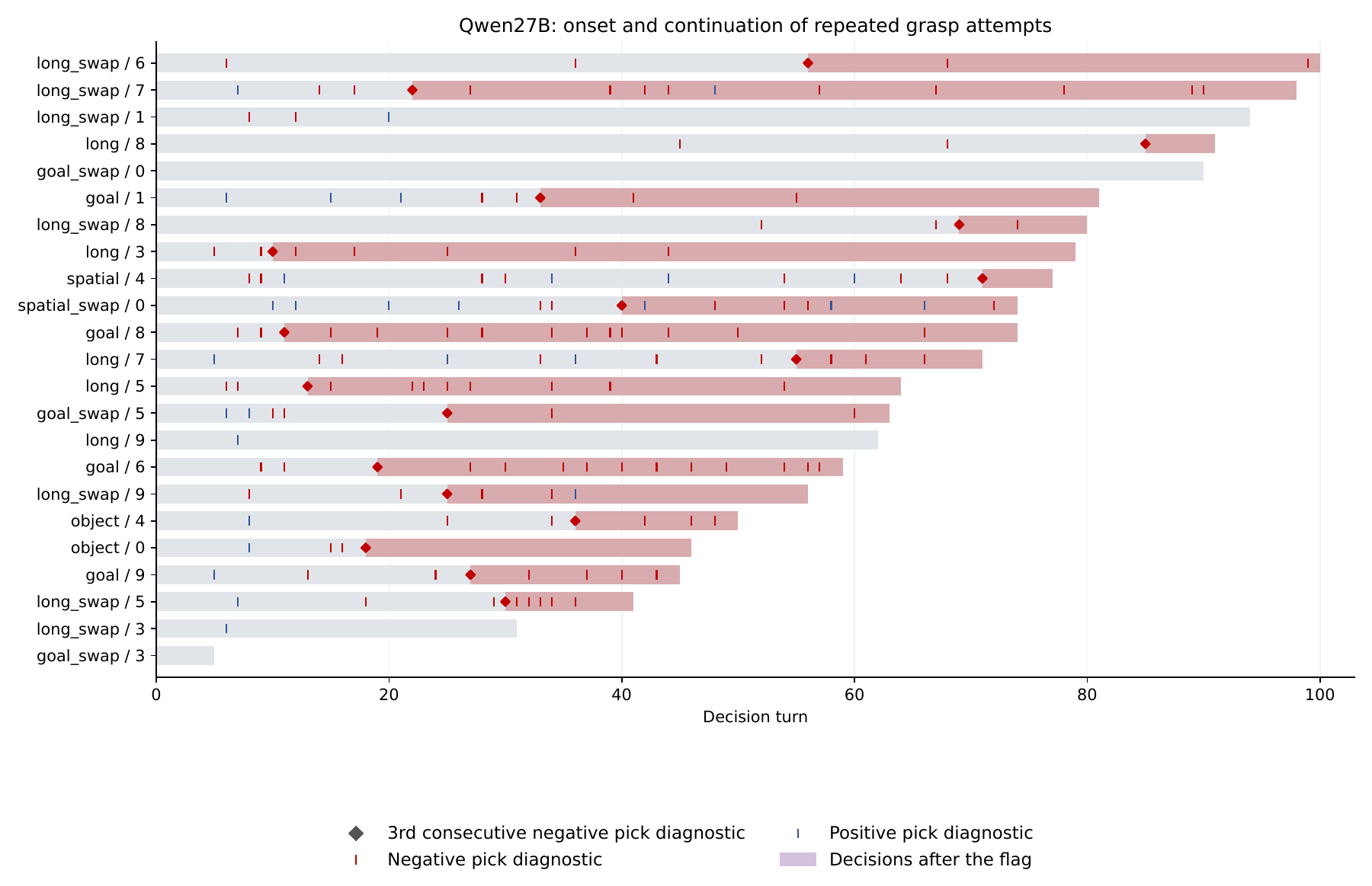}
  \caption{Failed Libero-Pro episodes of Qwen3.8-27B alone. After the flag the planner keeps issuing grasp attempts for most of the remaining turn budget.}
  \label{fig:retry_27b}
\end{figure*}

\begin{figure*}[t]
  \centering
  \includegraphics[width=\linewidth]{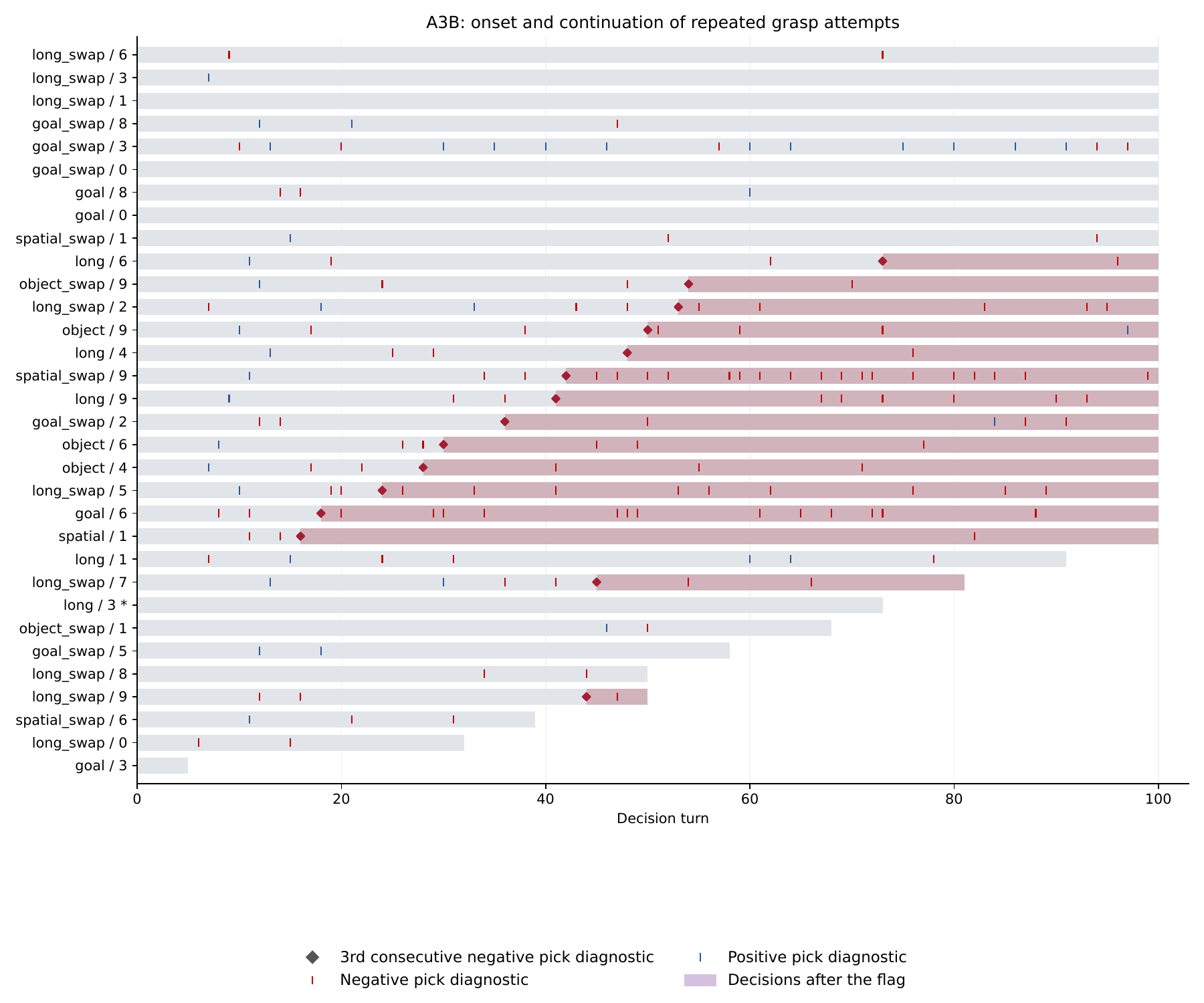}
  \caption{Failed Libero-Pro episodes of Qwen3.6-35B-A3B alone. Most episodes run into the 100-turn limit.}
  \label{fig:retry_3b}
\end{figure*}

\begin{figure*}[t]
  \centering
  \includegraphics[width=\linewidth]{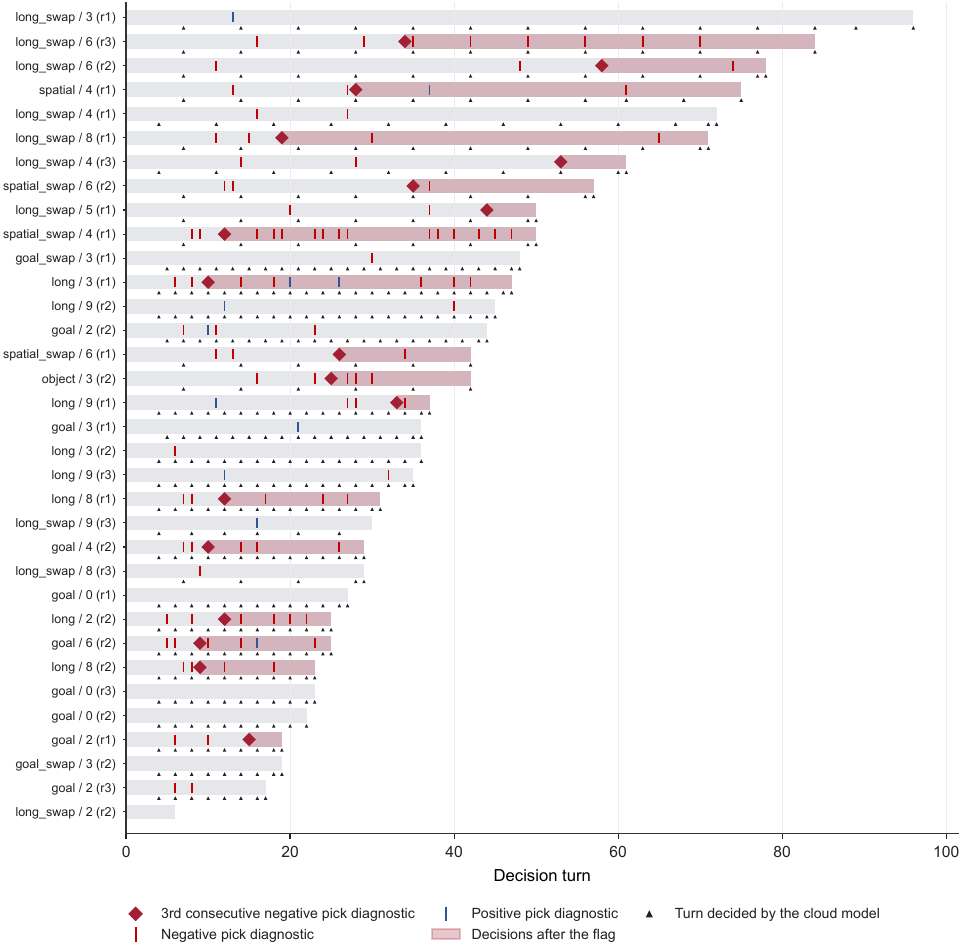}
  \caption{Failed Libero-Pro episodes of \we in fast mode (Qwen3.6-35B-A3B with GPT-6 Astra; 34 failed episodes of 240, r1--r3 denote the repeat). Triangles mark the turns decided by the cloud model, which ends the episodes long before the turn limit.}
  \label{fig:retry_xietong_3b}
\end{figure*}

Figs.~\ref{fig:retry_gpt6}--\ref{fig:retry_xietong_3b} trace the
failed Libero-Pro episodes of each planner.
We flag an episode at its third consecutive negative pick
diagnostic and examine how long it continues afterwards.
The cloud model stops soon after the flag
(Fig.~\ref{fig:retry_gpt6}), whereas the small models keep
repeating the grasp (Figs.~\ref{fig:retry_27b}
and~\ref{fig:retry_3b}).
Over 80 tasks and three repeats, a flagged failed episode
continues for 11.8 further turns with Cloud only, but
for 45.0 turns with Qwen3.8-27B alone and 65.7 turns with
Qwen3.6-35B-A3B alone.
With \we in fast mode (Fig.~\ref{fig:retry_xietong_3b}), the cloud
model takes a turn within one decision of the flag (median)
and the episode continues for only 22.3 further turns.
The cloud model ends 32 of the 34 failed episodes itself, and
none reaches the 100-turn limit, compared with 106 of 125
for the A3B planner alone.
The flag alone is not a stop signal: with \we, 68\% of the
flagged episodes still succeed, so the decision to continue
or stop is left to the cloud model.

\begin{figure*}[t]
  \centering
  \includegraphics[width=0.8\linewidth]{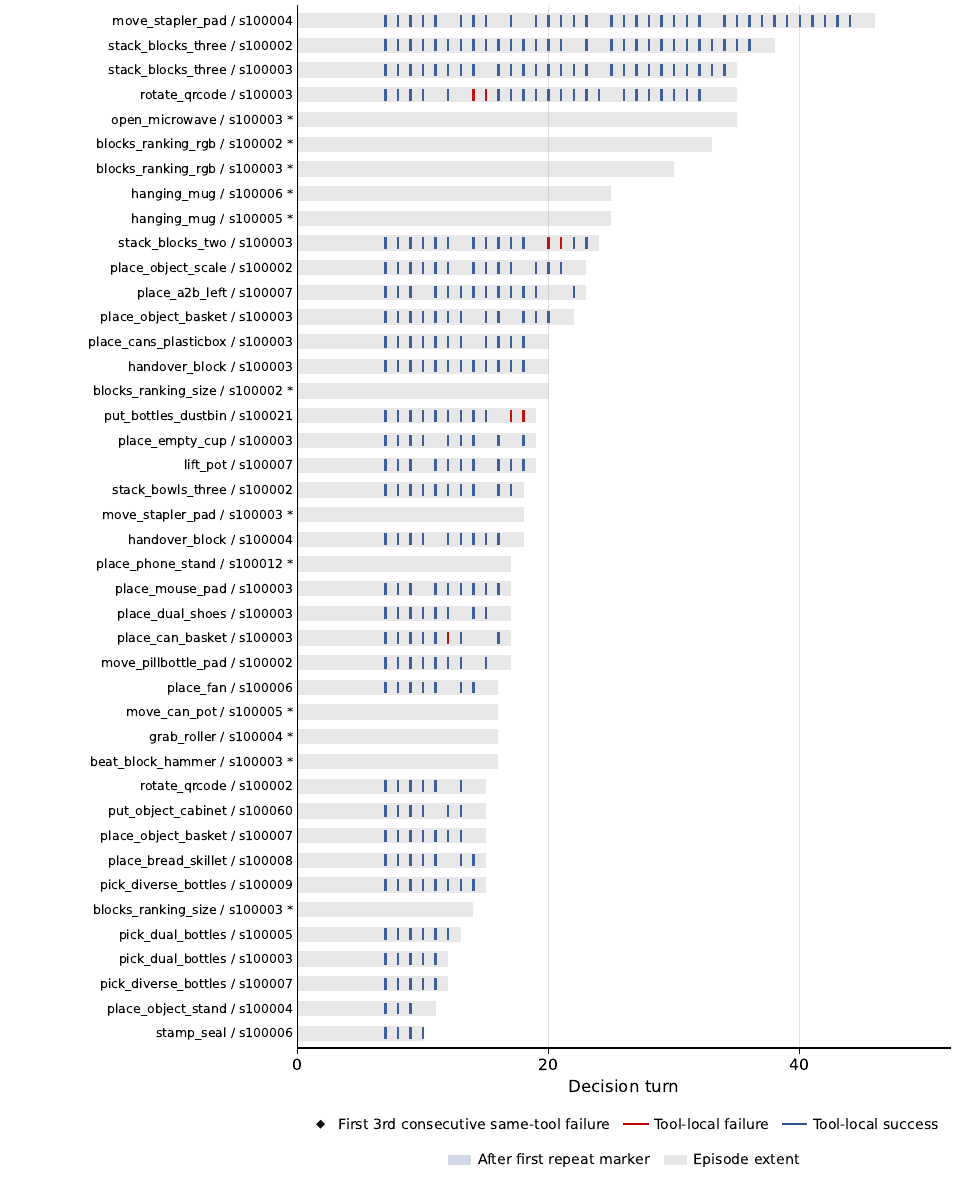}
  \caption{Failed RoboTwin episodes of Cloud only (GPT-6 Astra).}
  \label{fig:robotwin_retry_gpt6}
\end{figure*}

\begin{figure*}[t]
  \centering
  \includegraphics[width=0.8\linewidth]{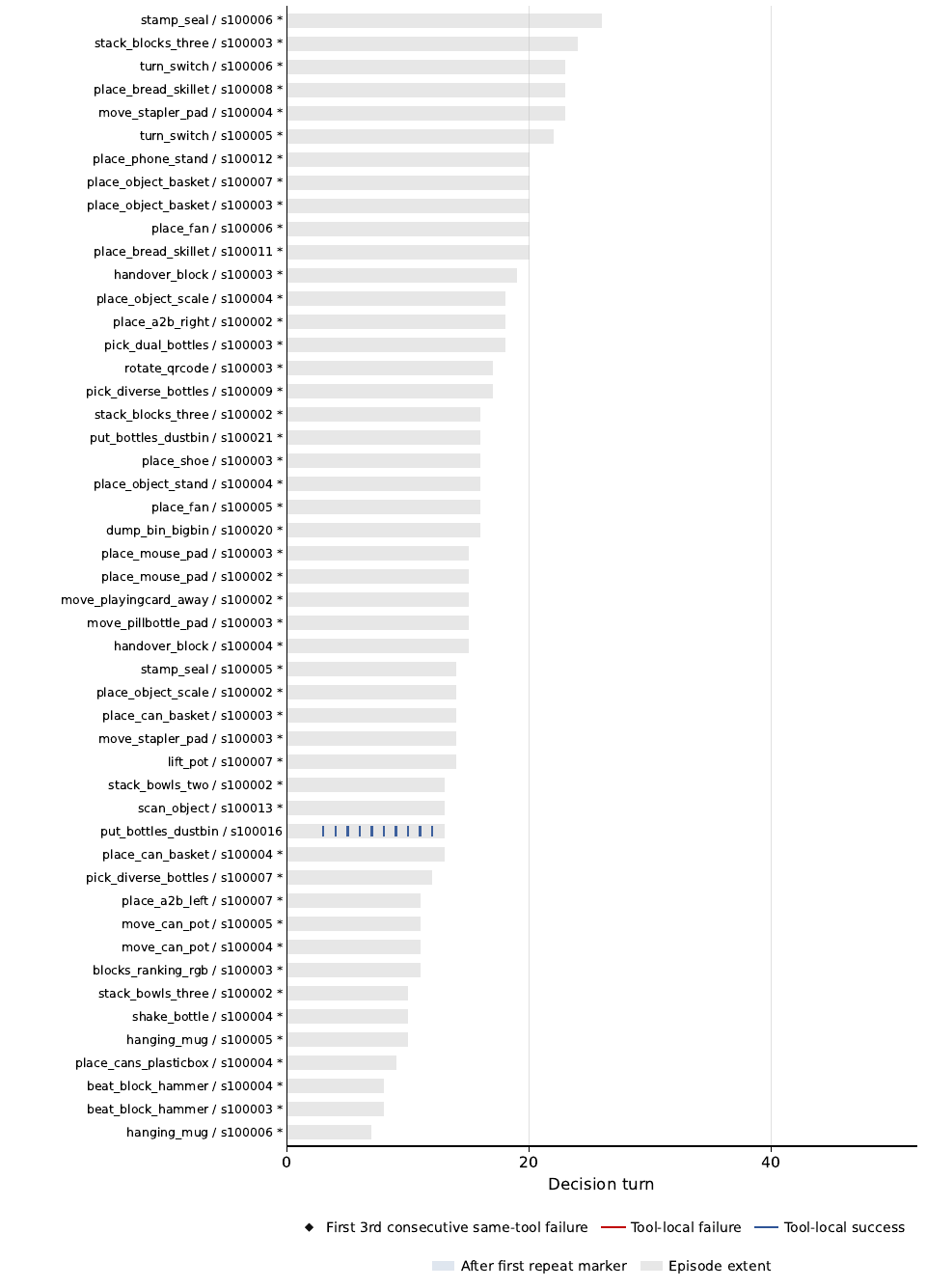}
  \caption{Failed RoboTwin episodes of Qwen3.8-27B alone.}
  \label{fig:robotwin_retry_27b}
\end{figure*}

\begin{figure*}[t]
  \centering
  \includegraphics[width=0.8\linewidth]{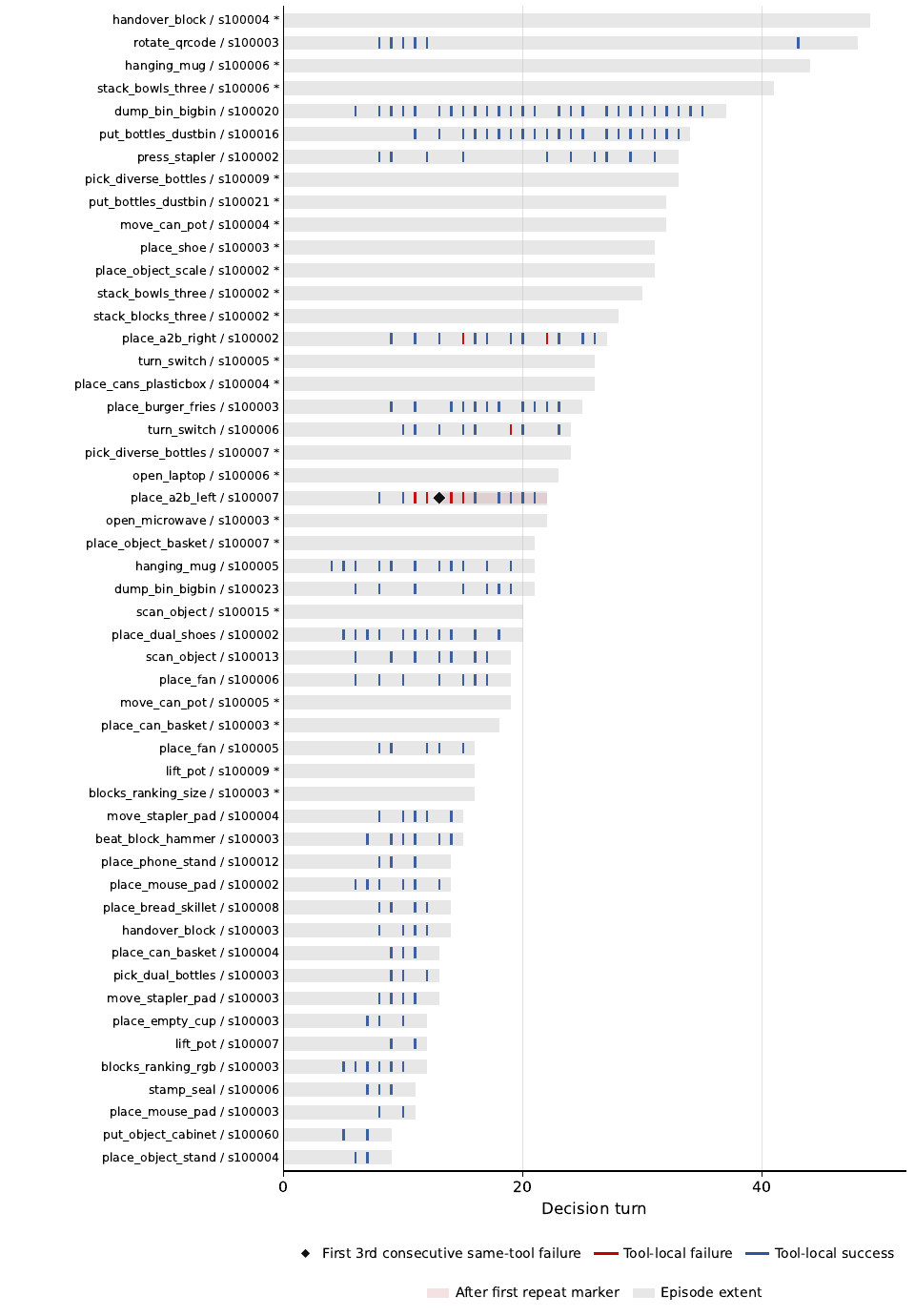}
  \caption{Failed RoboTwin episodes of Qwen3.6-35B-A3B alone. Most episodes run into the 50-turn limit.}
  \label{fig:robotwin_retry_3b}
\end{figure*}

\begin{figure*}[t]
  \centering
  \includegraphics[width=0.8\linewidth]{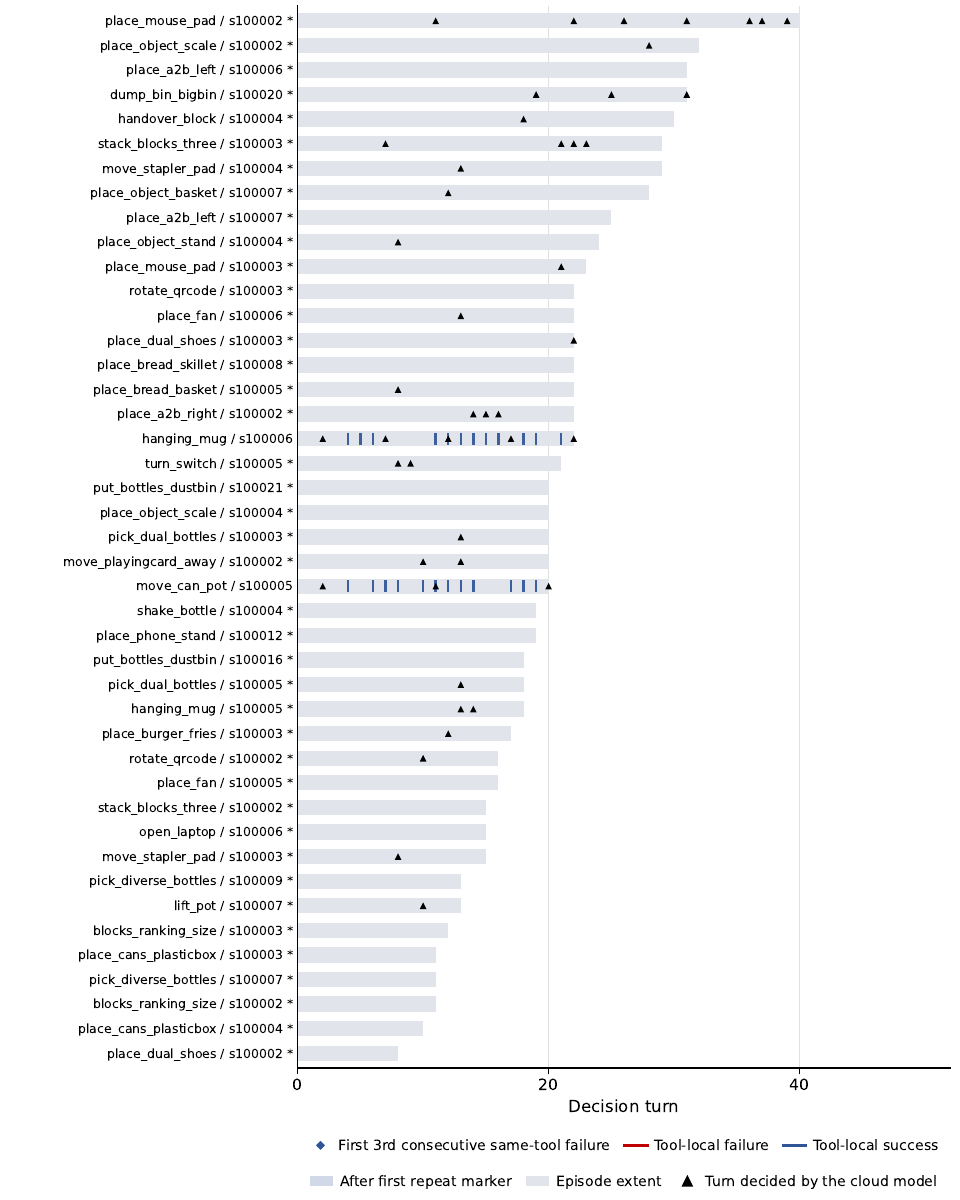}
  \caption{Failed RoboTwin episodes of \we (Qwen3.8-27B with GPT-6 Astra).}
  \label{fig:robotwin_retry_xietong_27b}
\end{figure*}

\begin{figure*}[t]
  \centering
  \includegraphics[width=0.8\linewidth]{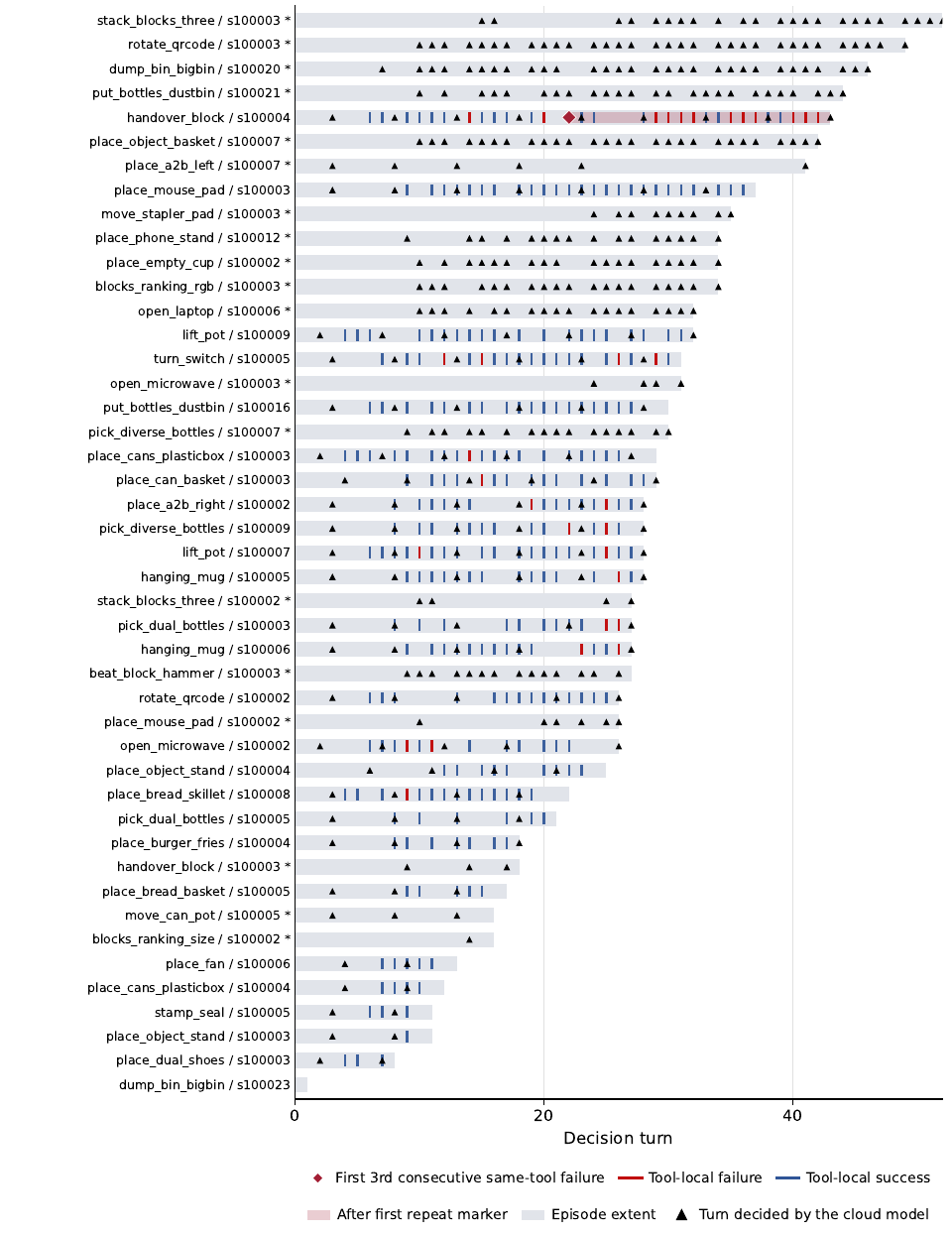}
  \caption{Failed RoboTwin episodes of \we in fast mode (Qwen3.6-35B-A3B with GPT-6 Astra).}
  \label{fig:robotwin_retry_xietong_3b}
\end{figure*}

\begin{figure*}[!t]
  \centering
  \includegraphics[width=0.7\linewidth]{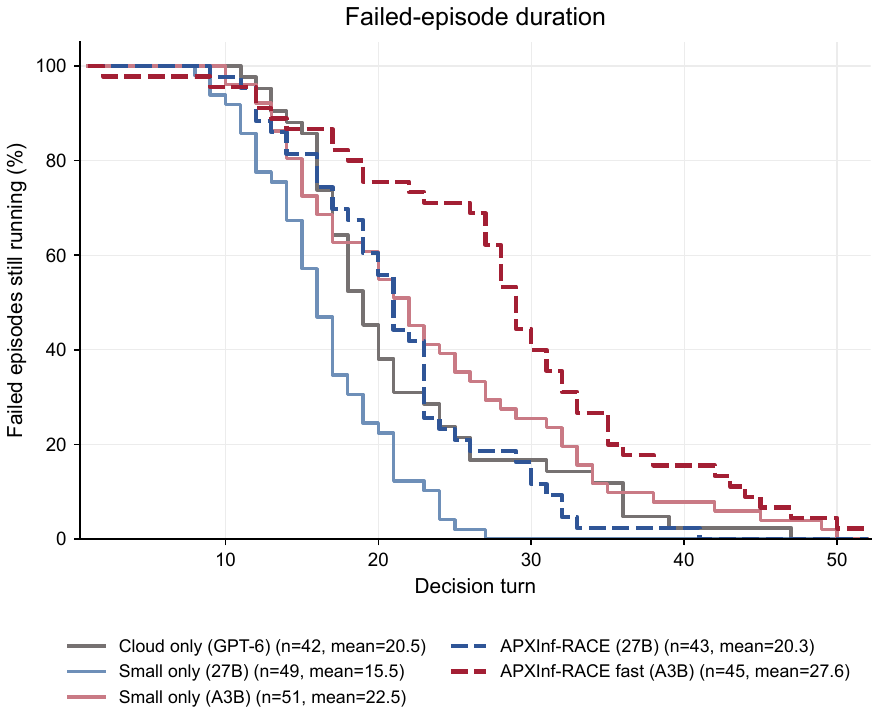}
  \caption{Duration of failed episodes on RoboTwin.}
  \label{fig:robotwin_duration}
\end{figure*}

Figs.~\ref{fig:robotwin_retry_gpt6}--\ref{fig:robotwin_duration}
show failed-episode trajectories on RoboTwin.
Unlike Libero-Pro and RoboCasa365, the 27B local planner
does not exhibit substantially longer failed trajectories
than cloud-only execution.
\we maintains a similar failed-episode decision count,
consistent with the small change in all-episode duration.

\begin{figure*}[t]
  \centering
  \includegraphics[width=0.8\linewidth]{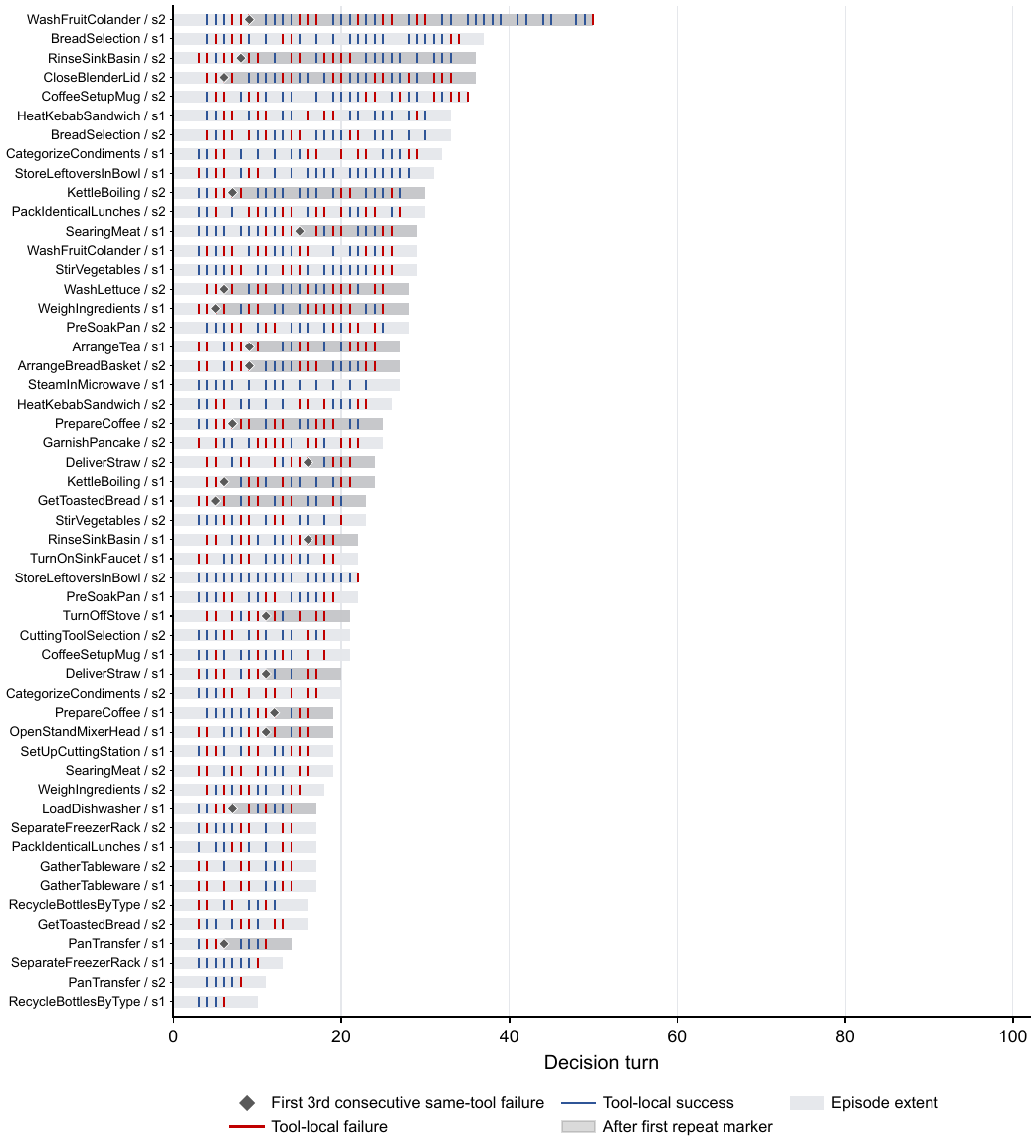}
  \caption{Failed RoboCasa365 episodes of Cloud only (GPT-6 Astra; 52 failed episodes of 100, mean 24.1 turns).}
  \label{fig:robocasa_retry_gpt6}
\end{figure*}

\begin{figure*}[t]
  \centering
  \includegraphics[width=0.8\linewidth]{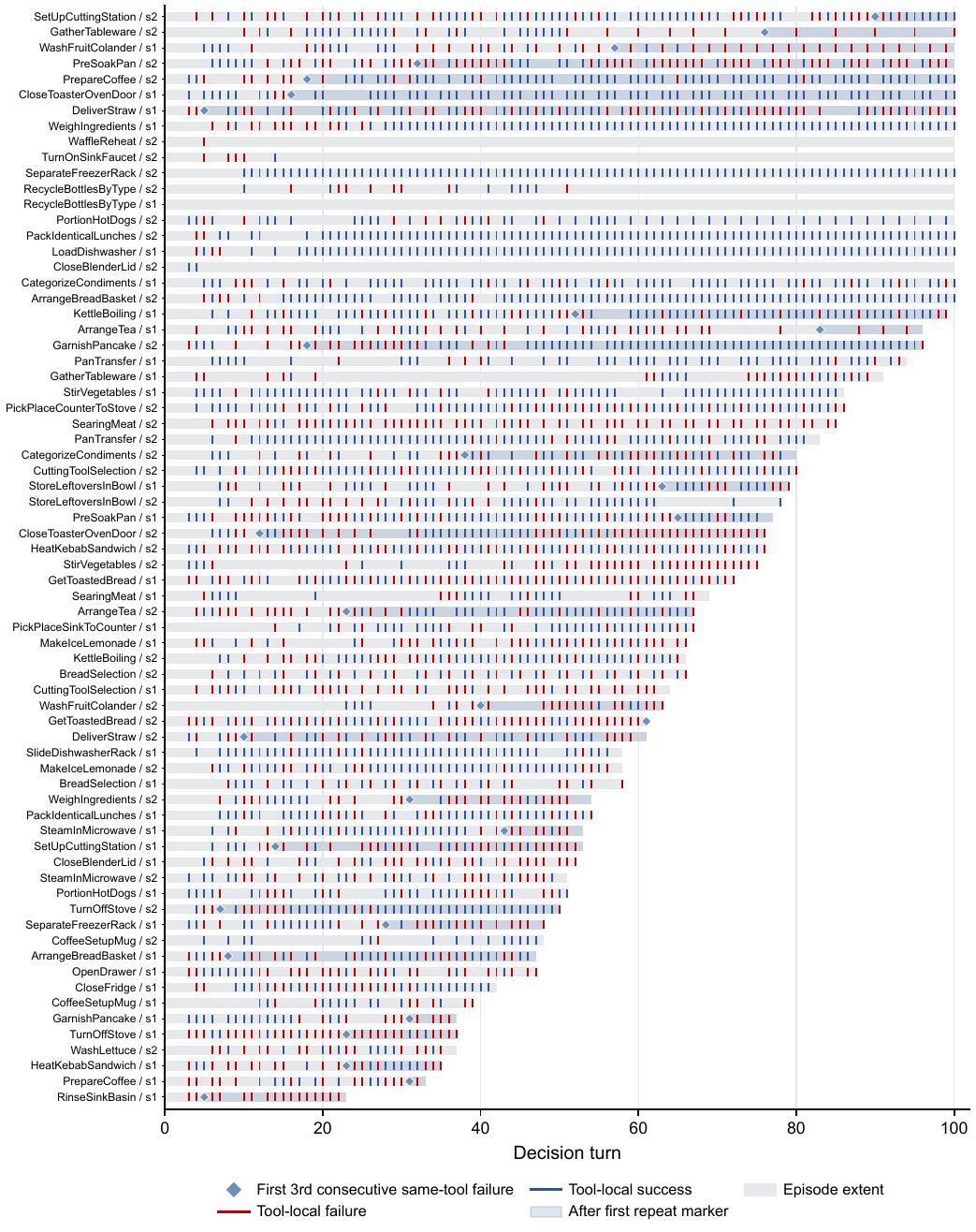}
  \caption{Failed RoboCasa365 episodes of Qwen3.8-27B alone (70 failed episodes of 100, mean 73.2 turns; 19 reach the 100-turn limit).}
  \label{fig:robocasa_retry_27b}
\end{figure*}

\begin{figure*}[t]
  \centering
  \includegraphics[width=0.8\linewidth]{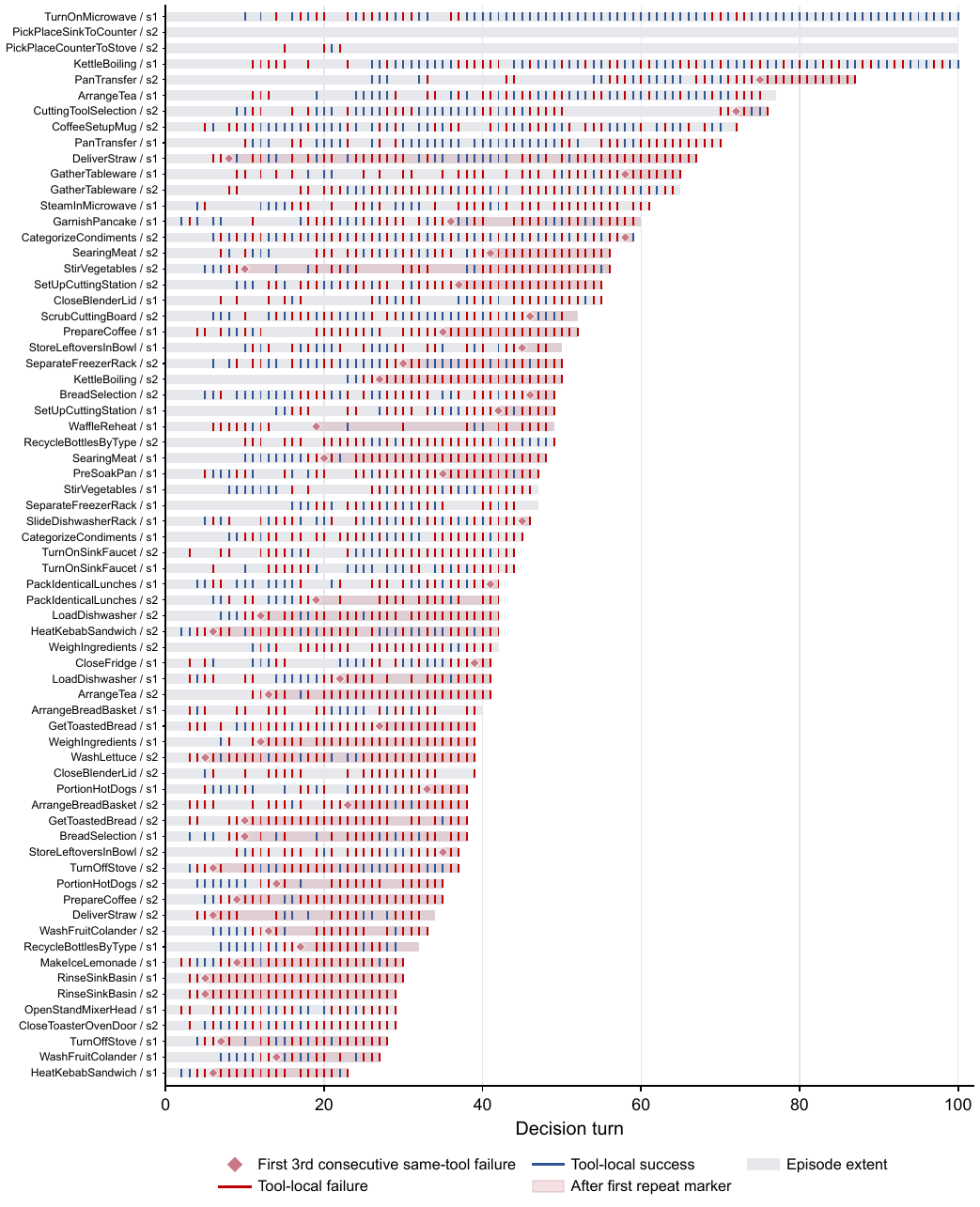}
  \caption{Failed RoboCasa365 episodes of Qwen3.6-35B-A3B alone (68 failed episodes of 99 valid, mean 49.2 turns).}
  \label{fig:robocasa_retry_3b}
\end{figure*}

\begin{figure*}[t]
  \centering
  \includegraphics[width=0.8\linewidth]{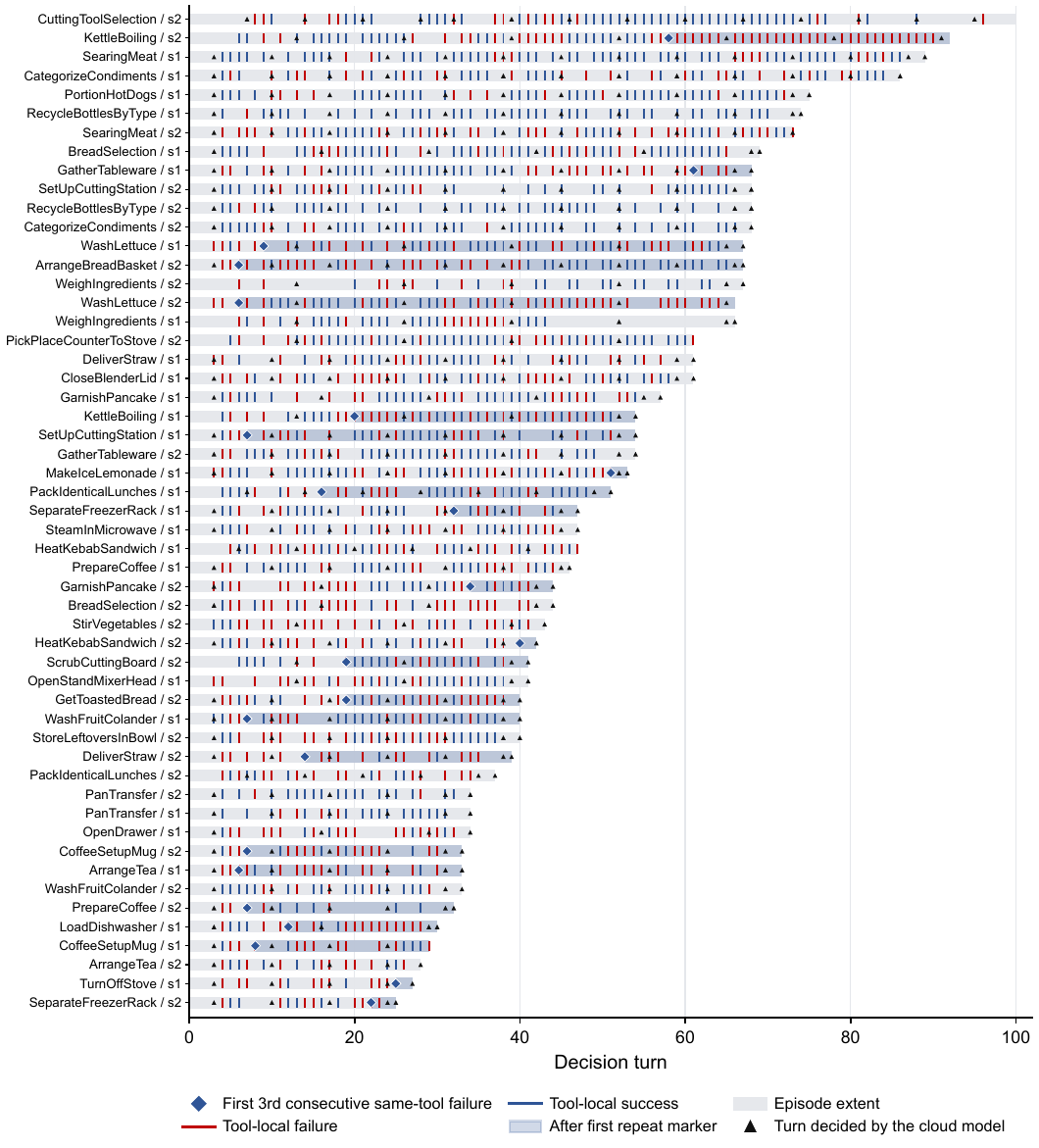}
  \caption{Failed RoboCasa365 episodes of \we (Qwen3.8-27B with GPT-6 Astra; 53 failed episodes of 100, mean 52.4 turns).}
  \label{fig:robocasa_retry_xietong_27b}
\end{figure*}

\begin{figure*}[t]
  \centering
  \includegraphics[width=0.8\linewidth]{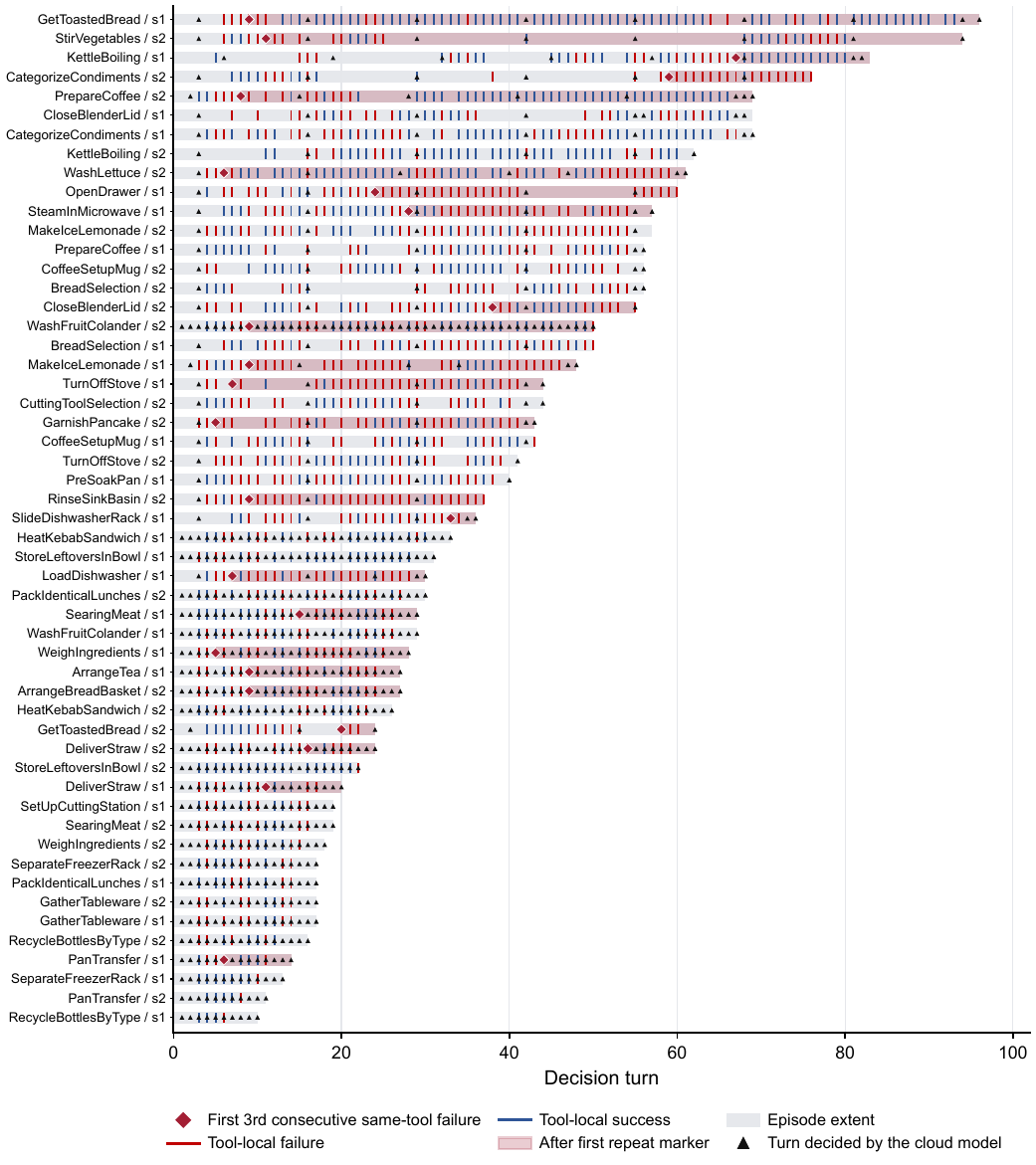}
  \caption{Failed RoboCasa365 episodes of \we in fast mode (Qwen3.6-35B-A3B with GPT-6 Astra; 53 failed episodes of 100, mean 40.0 turns, 0 reaching the 100-turn limit).}
  \label{fig:robocasa_retry_xietong_3b}
\end{figure*}

\begin{figure*}[!t]
  \centering
  \includegraphics[width=0.6\linewidth]{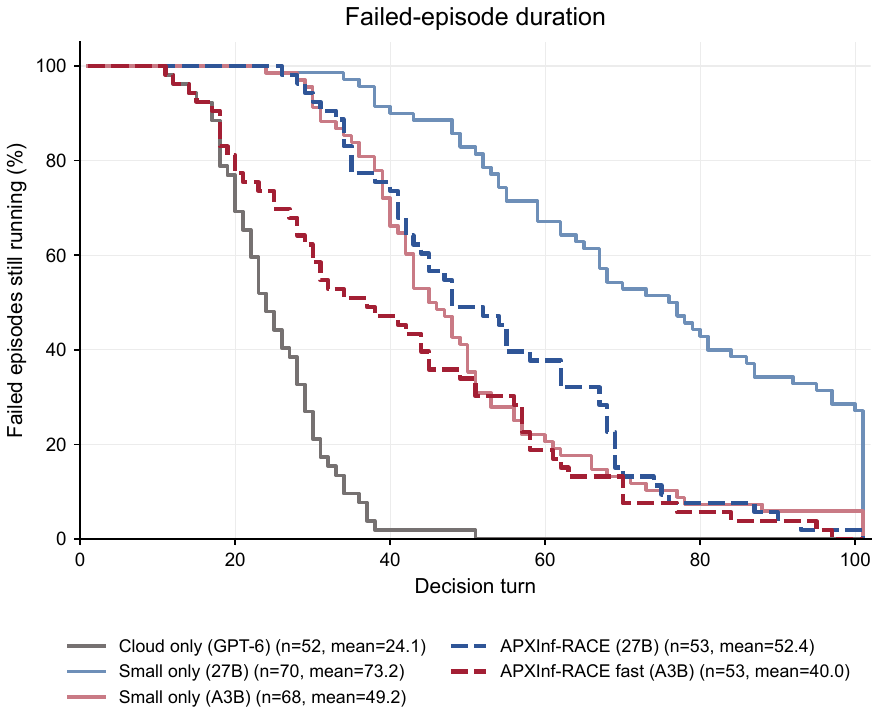}
  \caption{Duration of failed episodes on RoboCasa365 across all five planners.}
  \label{fig:robocasa_duration}
\end{figure*}

Figs.~\ref{fig:robocasa_retry_gpt6}--\ref{fig:robocasa_duration} present the corresponding failed-episode timelines and duration curves on RoboCasa365 (50 tasks $\times$ 2 test seeds, 100-turn limit).
Consistent with Libero-Pro, Cloud only terminates failed episodes early (mean 24.1 turns across 52 failures, 0 reaching the 100-turn limit), whereas Qwen3.8-27B alone persists for 73.2 turns on average with 19 of 70 failures exhausting the 100-turn budget.
With \we, periodic cloud interventions cut failed-episode length to 52.4 turns with Qwen3.8-27B (1 of 53 at the limit) and 40.0 turns in fast mode with Qwen3.6-35B-A3B (0 of 53 at the limit).

\end{document}